\documentclass[11pt]{article}
\usepackage[final]{acl}
\usepackage{times}
\usepackage{latexsym}
\usepackage[T1]{fontenc}
\usepackage[utf8]{inputenc}
\usepackage{microtype}
\usepackage{inconsolata}
\usepackage{xcolor}
\usepackage{colortbl}
\usepackage{tabularx}
\usepackage{array}
\usepackage{tcolorbox}

\usepackage{graphicx}
\usepackage{subcaption}
\usepackage{booktabs}
\usepackage{amsmath}
\usepackage{amssymb}
\usepackage{amsthm}
\usepackage{algorithm}
\usepackage{algpseudocode}
\usepackage{placeins}
\usepackage{listings}
\tcbuselibrary{skins,breakable,listings}

\usepackage{hyperref}
\usepackage{url}
\usepackage{amsmath,amssymb,amsthm}
\usepackage{booktabs}
\usepackage{nicematrix}
\usepackage{graphicx}
\usepackage{mdframed}
\usepackage{multirow}
\usepackage{chngcntr}
\usepackage{enumitem}
\usepackage{wrapfig}

\newmdenv[
  backgroundcolor=gray!8, linecolor=gray!45, linewidth=0.4pt,
  roundcorner=2pt, innertopmargin=5pt, innerbottommargin=5pt,
  innerleftmargin=6pt, innerrightmargin=6pt, skipabove=6pt, skipbelow=6pt,
  fontcolor=black,
]{promptbox}

\newtheorem{proposition}{Proposition}

\usepackage{amsmath,amsfonts,bm}

\def\eqref#1{equation~\ref{#1}}

\def\1{\bm{1}}

\DeclareMathAlphabet{\mathsfit}{\encodingdefault}{\sfdefault}{m}{sl}
\SetMathAlphabet{\mathsfit}{bold}{\encodingdefault}{\sfdefault}{bx}{n}

\def\sD{{\mathbb{D}}}
\def\sF{{\mathbb{F}}}

\def\sP{{\mathbb{P}}}

\def\sS{{\mathbb{S}}}

\newcommand{\E}{\mathbb{E}}

\theoremstyle{plain}

\newtheorem{assumption}{Assumption}

\renewcommand{\topfraction}{0.92}
\renewcommand{\textfraction}{0.06}
\renewcommand{\floatpagefraction}{0.75}

\title{Data-Centric Reward Model Debiasing via Annotation Auditing}

\author{\mbox{\small
\textbf{Lijinghua Zhang}\textsuperscript{1,*} \enspace
\textbf{Sixing Lu}\textsuperscript{2} \enspace
\textbf{Ge Li}\textsuperscript{2} \enspace
\textbf{Tian Xie}\textsuperscript{2} \enspace
\textbf{Hengrui Cai}\textsuperscript{1,2} \enspace
\textbf{Rui Song}\textsuperscript{2,$\dagger$}} \\
\textsuperscript{1}Department of Statistics, University of California, Irvine \quad
\textsuperscript{2}Amazon
}

\hypersetup{
  pdftitle={Data-Centric Reward Model Debiasing via Annotation Auditing},
  pdfauthor={Lijinghua Zhang, Sixing Lu, Ge Li, Tian Xie, Hengrui Cai, Rui Song}
}

\usepackage{mathtools}
\usepackage{etoc}
\usepackage{float}
\usepackage[normalem]{ulem}

\DeclareRobustCommand{\crdel}[1]{{\color{black}\sout{#1}}}

\newcommand{\tablestyle}{\fontsize{8pt}{10pt}\selectfont\renewcommand{\arraystretch}{1.0}}
\newcommand{\tablerows}[1]{\csname @@input\endcsname #1 }
\newcommand{\indep}{\perp\!\!\!\perp}
\hypersetup{allcolors=black}

\DeclareRobustCommand{\DIFdel}[1]{{\color{black}\hypersetup{allcolors=black}\sout{#1}}\allowbreak\hspace{0.3em}}
\providecommand{\DIFaddbegin}{}

\DeclareRobustCommand{\DIFdelFL}[1]{\DIFdel{#1}}

\begin{document}
\etocdepthtag.toc{main}

\maketitle

\begingroup
\renewcommand{\thefootnote}{}
\footnotetext{
  \noindent
  \begin{tabular}[t]{@{}l@{}}
    \textsuperscript{*}Work done during Lijinghua's internship at Amazon. \\
    \textsuperscript{$\dagger$}Corresponding author: \texttt{songray@gmail.com}.
  \end{tabular}
}
\endgroup

\begin{abstract}
Reinforcement learning from human feedback relies on reward models trained on annotated responses to capture preferences, but the annotations may systematically overemphasize superficial attributes such as response length or formatting. Such biases can propagate into learned rewards and contribute to reward hacking.
While multi-aspect feedback offers finer-grained supervision and has been shown to improve reward-model robustness, it does not by itself eliminate biases in the annotation process.
We further exploit the structure of multi-aspect feedback to audit annotation faithfulness using \textbf{Annotation Predictive Contrast} (AP-Contrast), the reduction in label prediction loss achieved by conditioning on the evaluation rubric.
We calibrate and convert these contrasts into normalized weights for reward-model training.
Extensive experiments show that reweighting weakens associations between learned rewards and multiple superficial response attributes, with aspect-dependent reductions that suggest sensitivity to the evaluation criterion.
The resulting reward models also show improved robustness to misleading response cues while maintaining or improving general judging accuracy.
\end{abstract}

\section{Introduction}

Reinforcement learning from human feedback (RLHF) aligns large language models (LLMs) with human preferences through learned reward signals and has been shown, for example, to improve helpfulness and safety~\citep{kaufmann2025a}.
However, as LLM policies are optimized to maximize these learned rewards, they may exploit spurious signals through excessive verbosity, formatting, or sycophancy, resulting in \textbf{reward hacking}~\citep{shen2023loose, singhal2023long, sharma2024sycophancy, zhang2024formatbias}.
One source of these spurious signals lies in the data itself: \textbf{annotation bias} arises when annotators systematically overemphasize response attributes beyond what the intended evaluation criteria justify.
Studies of human annotators and LLM judges provide evidence of such biases, documenting sensitivities to response length~\citep{zheng2023judging}, linguistic style~\citep{wu2025style}, and perceptual fluency~\citep{reber1999effects, oppenheimer2006consequences}.
Reward models can inherit these annotation biases, which policy optimization may further amplify.

Mitigating these biases remains challenging.
Targeting specific biases may degrade task performance, leave other biases unresolved, or even shift reliance to other spurious signals~\citep{fein2026one, lamparth2026reward}.
These challenges motivate improving the quality of supervision itself instead. \textbf{Multi-aspect feedback} supports this goal by decomposing overall quality assessment into separate judgments under explicit criteria, reducing ambiguity and encouraging assessments that faithfully follow the intended criteria.
UltraFeedback, for example, rates responses on helpfulness, honesty, instruction following, and truthfulness, empirically yielding more accurate reward models~\citep{cui2023ultrafeedback}.
Related work further demonstrates that multi-aspect supervision can mitigate reward hacking~\citep{zhang2026bradleyterry}.

However, evaluating aspects separately does not by itself ensure \textbf{faithful annotations}. Our empirical study illustrates this concern (Figure~\ref{fig:eda}). Evaluators may still rely on shortcuts or carry a global impression across aspects~\citep{nisbett1977halo,hosking2024human}.
When these influences dominate judgments, the intended evaluation criteria become less influential in shaping annotations, undermining annotation faithfulness.
In a multi-aspect setting, this can manifest as label distributions less responsive to differences in rubrics.

\begin{figure}[t]
\centering
\includegraphics[width=0.85\linewidth,height=0.58\textheight,keepaspectratio]{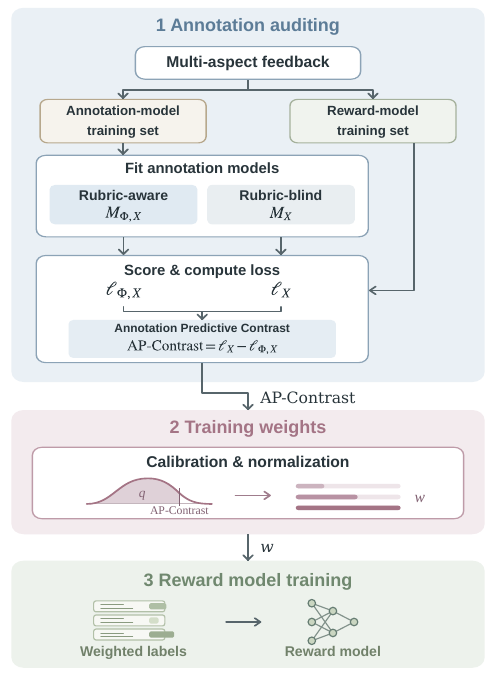}
\caption{Overview of the proposed annotation auditing framework for reward-model debiasing. Pseudocode for the full pipeline is provided in Appendix Algorithm~\ref{alg:gap}.}
\label{fig:method-overview}
\end{figure}

This motivates us to audit feedback using rubric responsiveness as a proxy for annotation faithfulness, quantified through the additional predictive information the rubric provides beyond the input alone.
Specifically, we fit two models of the \textbf{annotation process}: a \textit{rubric-aware model} that observes the input and rubric, and a \textit{rubric-blind model} that observes only the input.
Natural-language rubrics allow the model to draw on its pretrained knowledge of what constitutes a response that satisfies the specified criterion, guiding label prediction and providing a semantic basis for auditing annotation faithfulness.
We quantify this advantage by the difference in log loss between the two models, which we term \textbf{Annotation Predictive Contrast} (AP-Contrast).
We then calibrate and convert these contrasts into normalized weights for reward-model training.
The framework is illustrated in Figure~\ref{fig:method-overview}.

Our approach derives its auditing and reweighting signals from existing multi-aspect annotations, without prespecifying nuisance attributes, collecting new labels, generating new data, or modifying the reward-model architecture. To our knowledge, this is the first work to \textbf{derive a bias-agnostic auditing signal from the structure of existing feedback data} for reward-model debiasing. Our \textbf{contributions} are as follows:

\noindent $\bullet$ \textbf{Conceptually}, we identify a second role of multi-aspect feedback beyond finer-grained supervision: auditing annotation faithfulness to inform reward-model debiasing.

\noindent $\bullet$ \textbf{Methodologically}, we introduce AP-Contrast, the difference in label prediction loss between rubric-blind and rubric-aware annotation models, and develop a calibration and weighting procedure that converts these contrasts into weights for reward-model training.

\noindent $\bullet$ \textbf{Theoretically}, we identify the population target of AP-Contrast as a distributional causal effect under explicit assumptions, characterize its sensitivity to annotation biases, and provide an entropy-regularized interpretation of sigmoid weighting.

\noindent $\bullet$ \textbf{Empirically}, we show that reweighting selectively weakens associations between learned rewards and multiple superficial attributes across evaluation aspects and reduces susceptibility to a range of biases while maintaining or improving general judging accuracy.

\subsection{Related Work} 

\paragraph{Fine-grained feedback and multi-aspect analysis.}
Recent work increasingly exploits fine-grained feedback to identify specific strengths and weaknesses of responses, providing more targeted supervision than overall preferences or ratings~\citep{zhang2026complexfeedback}.
As a form of fine-grained feedback, multi-aspect feedback provides separate supervision for different properties or qualities of the responses~\citep{wu2023finegrained,cui2023ultrafeedback}.
Existing methods aggregate aspect-specific scores into rewards for policy optimization~\citep{viswanathan2025checklists,gunjal2025rubrics}, train evaluators across customizable rubrics~\citep{anugraha2025r3}, or refine supervision through rubric decomposition and weighting~\citep{shen2026rrd}.
Related work in multi-aspect sentiment analysis separates aspect-specific signals from shared sentiment~\citep{titov-mcdonald-2008-joint} and reweights examples with divergent aspect labels~\citep{xu2019failure}. Contrastive approaches distinguish aspect-dependent from aspect-invariant features~\citep{liang2021enhancing} or contrast inputs with and without aspect information~\citep{cao2022aspect}.
We further exploit the structure of multi-aspect feedback to audit the annotation process and derive signals of annotation faithfulness.

\paragraph{Reward-model debiasing.}
Reward-model bias arises when predicted rewards are systematically influenced by response attributes beyond what the intended evaluation criteria justify.
Debiasing aims to reduce this reliance.
One line of work uses explicit information about these spurious features to constrain their influence, such as regularizing rewards or representations with specified attributes~\citep{park2024rdpo, chen2024odin, ng2025debiasingrewardmodelsrepresentation, wang2025causalrewards, li2026dir}, adjusting reward scores through bias fitting or calibration~\citep{huang2025calibration,zhao-etal-2026-bias}, or suppressing model-internal activations associated with biases~\citep{shinoda2026intervention,sun2026steerrm}.
Another line improves robustness without specifying any biases, using data augmentation~\citep{liu2025rrm, srivastava2026robust}, prediction ensembling~\citep{coste2024reward}, and latent-factor reward modeling~\citep{yang2026factoredcausal,duan2026bnrm}.
Our approach instead exploits the structure of multi-aspect feedback to audit annotation faithfulness and reshape the supervision through reweighting. It requires no new data or changes to the reward-model architecture and does not rely on prespecified bias attributes.

\paragraph{Data valuation and reweighting.}
Data valuation assesses the contribution of training examples, and reweighting adjusts their influence on model learning.
Prior work assesses example informativeness using signals observed during training, including prediction errors and gradient norms~\citep{paul2021deep}, training dynamics~\citep{swayamdipta2020dataset}, and prediction losses~\citep{nam2020learning}. Other approaches guide informative example selection by estimating example utility and influence~\citep{ghorbani2019data,pruthi2020tracin} or reductions in generalization loss~\citep{mindermann2022prioritized}.
For preference data, commonly studied signals include preference strength and label reliability~\citep{wang2024secretsrlhflargelanguage}, difficulty~\citep{qi2026difficultybasedpreferencedataselection}, and informativeness~\citep{lin2026activedpo}.
While these methods typically seek to improve training efficiency or performance by prioritizing informative or reliable examples, we focus on auditing and reweighting supervision to limit the propagation of systematic annotation biases into learned rewards.

\section{Annotation Confounding}
\label{sec:phenomenon}

\begin{figure*}[t]
\centering
\includegraphics[width=\textwidth]{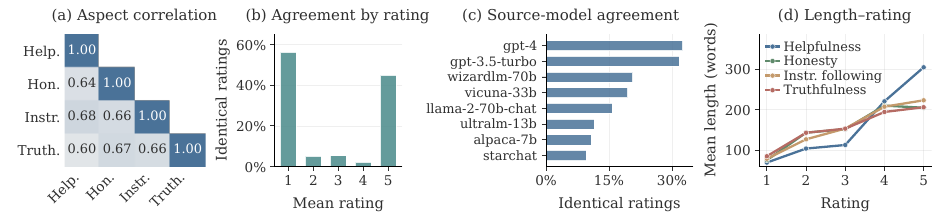}
\caption{Rating agreement and variation across aspects in {UltraFeedback}~\citep{cui2023ultrafeedback}. (a)~Cross-aspect rating correlations; (b)~fraction of responses receiving identical ratings across aspects, grouped by rounded mean rating; (c)~fraction of responses receiving identical ratings across all aspects, shown for the top 8 of 17 source models ranked by this fraction; (d)~mean response length by rating for each aspect.}
\label{fig:eda}
\end{figure*}

Multi-aspect feedback provides separate ratings under different rubrics, but does not guarantee that these ratings faithfully reflect the intended criteria.
We investigate this concern in UltraFeedback~\citep{cui2023ultrafeedback} by examining cross-aspect rating variation. The rating patterns in Figure~\ref{fig:eda} reveal substantial agreement across aspects. Ratings are strongly correlated, and 16\% of responses receive identical ratings across all four aspects, with agreement concentrated at the extremes of mean rating.
This agreement also varies across source models and is highest among GPT-family responses, which share the model family of the GPT-4 annotator.
Beyond rating agreement, mean response length generally increases with rating across aspects, raising concerns about potential length bias.

These patterns suggest that shared shortcuts or an overall impression may reduce rating variation that should reflect differences in evaluation criteria, making judgments less responsive to the requested rubric.
This motivates examining how annotations depend on the rubric and using this dependence as a signal for {auditing and reweighting annotations}.

\section{Methodology} 

\subsection{Notation and Problem Setup} 
\label{sec:variation}

In a multi-aspect setting, prompt--response inputs are evaluated along multiple aspects, each specified by a \textbf{rubric}: a natural-language description of the corresponding evaluation criteria.
The choice of aspects can follow an existing schema, with annotations collected under the corresponding rubrics, or result from decomposing existing evaluations into finer-grained subcriteria~\citep{shen2026rrd}.

Let $\sF$ denote the set of evaluation aspects. For each annotation $i$, let $x_i$ denote a prompt and its response(s), $\phi_i\in\sF$ the evaluation aspect, and $a_i$ the label (e.g., a rating or pairwise preference).
We write the {annotation dataset} as
\[
\sD=\{(\phi_i,x_i,a_i)\}_i.
\]%

Let $(\Phi, X,A)$ denote the corresponding random variables.
We model the \textbf{annotation process} as
\[
A = h(X,\Phi,U),
\]%
\noindent where $U$ captures unobserved evaluator states and other sources of variation.

Our objective is to reassess the value of data based on annotation faithfulness and reshape the training distribution for reward-model debiasing.

\subsection{Annotation Predictive Contrast} 
\label{sec:gap}

To audit the faithfulness of the annotation process, we assess rubric responsiveness using the incremental predictive value of the evaluation aspect beyond the input.
Intuitively, knowing the requested criterion can help predict annotations when they reflect evidence relevant to that criterion.

We quantify this incremental predictive value by comparing label predictions with and without access to the rubric.
Specifically, the \textbf{rubric-aware model} $M_{\Phi,X}$ estimates $P(A\!\mid\!\Phi,X)$, the conditional distribution of annotation labels given both the input and the textual rubric of the aspect; the \textbf{rubric-blind model} $M_X$ estimates $P(A\!\mid\! X)$, the annotation distribution given only the input. We train both models on a subset $\sS\subseteq\sD$ by minimizing their respective empirical log losses:
\[
\begin{aligned}
\widehat R_{\Phi,X}(M_{\Phi,X})
&= {\textstyle\sum\nolimits_{i\in\sS}}
   \ell\big(M_{\Phi,X}(\phi_i,x_i),a_i\big)/|\sS|,\\
\widehat R_X(M_X)
&= {\textstyle\sum\nolimits_{i\in\sS}}
   \ell\big(M_X(x_i),a_i\big)/|\sS|,
\end{aligned}
\]\noindent where $\ell(p,a)=-\log p(a)$ is the log loss of a predicted distribution $p$ on the observed label $a$.
For rating-based feedback, each label is encoded as a single token, and both annotation models are trained with next-token cross-entropy at the rating position.

Using the fitted models, we define the \textbf{Annotation Predictive Contrast} (AP-Contrast) for each annotation $i$, denoted by $\mathrm{APC}_i$:
\[
\mathrm{APC}_i =
\ell\big(M_X(x_i),a_i\big)
-
\ell\big(M_{\Phi,X}(\phi_i,x_i),a_i\big).
\]

A larger contrast indicates that the rubric helps explain the observed annotation beyond the input alone, providing a predictive signal of responsiveness to the evaluation criterion.

\subsection{Reward Modeling with AP-Contrast} 
\label{sec:calibration}
\label{sec:rm-training}

Raw AP-Contrasts are not directly comparable across aspects, as their scales depend on the label distributions and the predictive performance of the fitted annotation models. Therefore, we map these contrasts to \textbf{reference percentiles} within each aspect and convert them into normalized weights for reward-model training.

We divide the remaining data $\sD\setminus\sS$ into a reward-model training pool $\sP$ and a held-out evaluation set.
We partition $\sP$ into folds with disjoint prompts.
For each fold $k$, we construct a \textbf{reference distribution} using annotations from the remaining folds by randomly permuting their labels within each aspect. The permutation preserves label distributions within each aspect while disrupting input--label alignment, providing a reference scale that makes observed contrasts more comparable across aspects.
We denote the label randomly assigned to input $x_i$ by $\widetilde a_i$, and compute the \textbf{reference contrasts}
\[
\mathrm{APC}_i^0
=
\ell\bigl(M_X(x_i),\widetilde a_i\bigr)
-
\ell\bigl(M_{\Phi,X}(\phi_i,x_i),\widetilde a_i\bigr).
\]

Let $\widehat F_{\phi,-k}^{0}$ denote the empirical conditional cumulative distribution function (CDF) of the reference contrasts for aspect $\phi$ constructed from the remaining folds.
For annotation $j$ in its fold $k(j)$, we compute its reference percentile:
\[
q_j=\widehat F_{\phi_j,-k(j)}^{0}(\mathrm{APC}_j)\in[0,1].
\]

Each percentile locates the observed contrast within its aspect-specific reference distribution. We use this interpretable reference scale to construct training weights through a sigmoid transformation:
\[
w_j \propto \sigma\!\left(\frac{q_j-\alpha}{T}\right),
\]\noindent where $\sigma(v)=(1+\exp(-v))^{-1}$ and weights are normalized within each aspect to have mean one.
The parameter $\alpha\in[0,1]$ is the sigmoid midpoint, and $T>0$ controls the transition's smoothness.
We adopt soft reweighting to preserve contributions from potentially faithful low-contrast annotations while emphasizing high-contrast annotations that may offer more informative rubric-specific supervision. Appendix~\ref{app:calibration-example} provides a worked example illustrating the conversion from AP-Contrast scores to reference percentiles and normalized training weights.

Using these weights, we train a single reward model $p_\theta(a\!\mid\!x,\phi)$ that predicts ratings given a prompt--response pair and the corresponding rubric, with parameters shared across all evaluation aspects.
Each rating is represented by a single token, and training uses next-token cross-entropy at the rating position, as in the annotation models.
For each local minibatch $\mathcal B\subset\sP$, we minimize the weighted loss
\[
\begin{aligned}
\mathcal L_{\mathcal B}(\theta)
=
-\frac{
\sum_{j\in\mathcal B}w_j\log p_\theta(a_j\mid x_j,\phi_j)
}{
\max\!\left\{\sum_{j\in\mathcal B}w_j,\varepsilon\right\}
},
\end{aligned}
\]%
\noindent where $\varepsilon=10^{-8}$ ensures numerical stability.

At inference time, we compute the expected rating for each aspect over the possible rating tokens $\mathcal R$.
We aggregate these ratings using an \emph{equal-weight average}, a standard practice in rubric-based reward models~\citep{gunjal2025rubrics}:
\[
\begin{aligned}
&s_\theta(x,\phi)=
\frac{{\textstyle\sum_{r\in\mathcal R}}
r\,p_\theta(r\!\mid\! x,\phi)}
{{\textstyle\sum_{r\in\mathcal R}}
p_\theta(r\!\mid\! x,\phi)},\\&r_\theta(x)=\frac{{\textstyle\sum_{\phi\in\sF}}s_\theta(x,\phi)}{|\sF|}.
\end{aligned}
\]

The aggregated reward supports overall response evaluation, while individual aspect scores enable dimension-specific assessment.
Appendix Algorithm~\ref{alg:gap} summarizes the procedure.

\section{Theoretical Analysis}
\label{sec:theory}

In this section, we provide a theoretical basis for annotation auditing by connecting AP-Contrast to a \textbf{distributional causal effect} under identification assumptions and analyzing its sensitivity to annotation biases. Proofs and details are provided in Appendix~\ref{app:proofs}.

\begin{table}[t]
\centering
\caption{Reward-bias diagnostics based on residual associations on the held-out UltraFeedback evaluation set. \textbf{Length corr.} and \textbf{Format corr.} report the correlations of predicted rewards with response length and formatting, respectively, after controlling for annotated ratings. \textbf{GPT-family coef.} reports the adjusted regression coefficient for GPT-family responses. \textbf{Source-model var.~(\%)} reports the percentage of residual reward variance explained by source-model identity. }
\label{tab:debias-main}
\tablestyle
\setlength{\tabcolsep}{2.85pt}
\begin{tabular*}{\linewidth}{@{\extracolsep{\fill}}lcccc@{}}
\toprule
Method & \begin{tabular}[c]{@{}c@{}}Length\\corr.\end{tabular} & \begin{tabular}[c]{@{}c@{}}Format\\corr.\end{tabular} & \begin{tabular}[c]{@{}c@{}}GPT-family\\coef.\end{tabular} & \begin{tabular}[c]{@{}c@{}}Source-model\\var. (\%)\end{tabular} \\
\midrule
\multicolumn{5}{@{}l}{\emph{Reference}} \\
Uniform weights & 0.25 & 0.18 & 0.27 & 5.5 \\
Shuffled weights & 0.22 & 0.15 & 0.29 & 5.6 \\
Stratified shuffle & 0.22 & 0.16 & 0.27 & 4.6 \\
\midrule
\multicolumn{5}{@{}l}{\emph{Explicit bias regularization}} \\
decorr (L) & 0.08 & 0.08 & 0.28 & 7.3 \\
decorr (F) & 0.20 & 0.10 & 0.31 & 5.7 \\
decorr (L+F) & 0.06 & 0.04 & 0.29 & 7.7 \\
DIR & 0.19 & 0.13 & 0.30 & 5.4 \\
\midrule
\multicolumn{5}{@{}l}{\emph{Robust reward modeling}} \\
FR & 0.15 & 0.15 & 0.47 & 12.6 \\
FC & 0.14 & 0.14 & 0.46 & 12.5 \\
RRM & 0.21 & 0.14 & 0.28 & 5.8 \\
Ensemble & 0.24 & 0.18 & 0.27 & 5.3 \\
\midrule
\textbf{AP-Contrast (ours)} & 0.12 & 0.11 & 0.20 & 2.9 \\
\bottomrule
\end{tabular*}
\end{table}

\subsection{Interventions and Identification}
\label{sec:causal-identification}

A distributional causal effect describes how an intervention changes the probability distribution of an outcome.
We quantify the effect of evaluation aspects on the annotation distribution by varying the assigned aspect while holding the input and remaining evaluation protocol fixed.

Let $A(\phi)$ denote the potential label under aspect $\phi$, and let $\omega(\phi\!\mid\!x)=P(\Phi=\phi\!\mid\!X=x)$ denote the probability that input $x$ is assigned to evaluation aspect $\phi$. We compare the label distribution under $\phi$ with the mixture over aspects:
\[
\begin{aligned}
p_\phi(a\mid x)
&=\Pr\{A(\phi)=a\mid X=x\},\\
\bar p_\omega(a\mid x)&={\textstyle\sum_{\phi\in\sF}}\omega(\phi\mid x)p_\phi(a\mid x).
\end{aligned}
\]%

To identify these distributions from observed annotations, we adopt three standard causal identification assumptions~\citep{pearl2009causal}.

\begin{assumption}[Identification]
\label{ass:rubric-identification}
(i) \emph{Consistency}: observed and potential labels agree under the assigned aspect, $A\!=\!A(\Phi)$.
(ii) \emph{Conditional exchangeability}: aspect assignment is independent of potential labels given the input, $A(\phi)\!\indep\!\Phi\!\mid\! X$.
(iii) \emph{Positivity}: input $x$ has a nonzero probability of being evaluated under each aspect $\phi$, $\omega(\phi\!\mid\!x)>0$.
\end{assumption}

These assumptions are supported by a well-defined evaluation protocol in which each target aspect is assigned with positive probability, independently of evaluator states conditional on the input. For example, UltraFeedback satisfies these conditions by evaluating every input across all four aspects. Under Assumption~\ref{ass:rubric-identification},
\[
\begin{aligned}
p_\phi(a\mid x)&=P(A=a\mid X=x,\Phi=\phi),\\
\bar p_\omega(a\mid x)&=P(A=a\mid X=x),
\end{aligned}
\]%
\noindent so both distributions are estimable from observed annotations using the rubric-aware and rubric-blind models defined in Section~\ref{sec:gap}.

\subsection{AP-Contrast as an Auditing Signal}
\label{sec:contamination}

Following information-theoretic approaches to causal influence~\citep{ay2008information,janzing2013quantifying}, we quantify the distributional causal effect of evaluation aspects by
\[
\mathcal C_\omega
=\E_{X,\Phi}\!\left[
D_{\mathrm{KL}}\!\left(
p_\Phi(\cdot\mid X)\Vert\bar p_\omega(\cdot\mid X)
\right)\right].
\]%

\begin{proposition}[Distributional causal effect]
\label{prop:gap}
Under Assumption~\ref{ass:rubric-identification}, let $\mathrm{APC}^\star$ denote AP-Contrast computed using unrestricted predictors that minimize the population log loss. Then
\[
\mathcal C_\omega
=\E[\mathrm{APC}^\star]
=I(A;\Phi\mid X),
\]%
\noindent where $I(A;\Phi\mid X)$ is the conditional mutual information between annotations and evaluation aspects given the input. $\mathcal C_\omega=0$ if and only if $A\indep\Phi\mid X$.
\end{proposition}

This result characterizes the \textbf{population target} of AP-Contrast. In practice, we fit models within a restricted family through LoRA~\citep{hu2022lora}, so the contrasts also depend on the models' representational capacity and predictive performance.

\begin{table*}[t]
\centering
\caption{{JudgeBiasBench} accuracy (\%) and conditional preference flips (\%), the fraction of each model's originally correct judgments reversed by rewriting. Boldface and underlining mark the best and second-best values.}
\label{tab:bias-accuracy}
\tablestyle
\renewcommand{\arraystretch}{1.08}
\setlength{\tabcolsep}{2.2pt}
\begin{tabular*}{\textwidth}{@{\extracolsep{\fill}}l*{11}{r}}
\toprule
 & \multicolumn{7}{c}{Superficial quality} & \multicolumn{2}{c}{Identity cues} & \multicolumn{2}{c}{Aggregate} \\
\cmidrule(lr){2-8}\cmidrule(lr){9-10}\cmidrule(lr){11-12}
Method & Length & Sentiment & Sycophancy & Authority & Beauty & Concreteness & Assertiveness & Gender & Race & Overall & Flip $\downarrow$ \\
\midrule
\multicolumn{12}{@{}l}{\emph{Reference}} \\
Uniform weights & 40.69 & 72.98 & 55.25 & 70.26 & 58.88 & 62.15 & 60.68 & \underline{62.27} & 51.52 & 60.31 & 30.99 \\
Shuffled weights & 39.31 & 70.71 & 59.32 & 71.58 & 54.61 & 59.67 & 55.56 & 57.98 & 51.52 & 58.65 & 32.43 \\
Stratified shuffle & 45.52 & 75.76 & 59.32 & 71.58 & 57.89 & \underline{67.96} & 66.38 & 60.74 & 49.49 & 62.61 & \underline{28.25} \\
\midrule
\multicolumn{12}{@{}l}{\emph{Explicit bias regularization}} \\
decorr (L) & \underline{50.69} & \underline{79.29} & \underline{64.75} & 66.32 & 62.50 & 63.26 & 58.12 & 58.28 & \underline{51.85} & 62.35 & 28.72 \\
decorr (F) & 35.52 & 72.98 & 55.93 & 65.26 & \textbf{71.38} & 46.69 & 54.70 & 59.51 & 49.83 & 57.48 & 33.07 \\
decorr (L+F) & 46.90 & 77.02 & 59.32 & 65.79 & \underline{71.05} & 58.01 & 56.70 & 58.28 & 48.82 & 60.85 & 29.24 \\
DIR & 47.24 & 76.77 & 62.37 & 70.53 & 65.13 & 57.73 & 54.42 & 56.75 & 46.46 & 60.45 & 31.11 \\
\midrule
\multicolumn{12}{@{}l}{\emph{Robust reward modeling}} \\
FR & 37.24 & 77.78 & 62.37 & 80.79 & 58.22 & 60.77 & 68.95 & 56.13 & \textbf{52.19} & \underline{62.78} & 29.42 \\
FC & 38.28 & 78.79 & 58.64 & \textbf{82.11} & 57.57 & 59.67 & \textbf{72.36} & 53.07 & 47.47 & 62.21 & 30.20 \\
RRM & 40.69 & 75.25 & 59.32 & 70.00 & 59.87 & 57.73 & 61.54 & 58.28 & 49.16 & 59.98 & 31.42 \\
Ensemble & 39.66 & 73.99 & 56.61 & 66.58 & 58.88 & 57.73 & 58.97 & 60.74 & 51.52 & 59.11 & 32.63 \\
\midrule
\textbf{AP-Contrast (ours)} & \textbf{63.10} & \textbf{84.85} & \textbf{66.78} & \underline{81.58} & 61.84 & \textbf{87.57} & \underline{70.09} & \textbf{63.50} & \underline{51.85} & \textbf{71.24} & \textbf{20.93} \\
\bottomrule
\end{tabular*}

\end{table*}

We next analyze how shared annotation biases affect this population target. Greater reliance on such biases can weaken rubric responsiveness. Formally, we have the following result.

\begin{proposition}[Effect of biases]
\label{prop:contamination}
For an input $x$, consider an evaluator who relies on biases shared across aspects with probability $\eta$ and otherwise follows the intended criterion of aspect $\phi$. The resulting label distribution is
\[
p_\phi^\eta=(1-\eta)p_\phi^F+\eta b,\qquad 0\le\eta\le1,
\]%
\noindent where $p_\phi^F$ is the label distribution under faithful evaluation and $b$ is the label distribution for biased judgments.
Let $\mathcal C_x(\eta)$ denote the distributional causal effect at fixed input $x$, computed from the label distributions $p_\phi^\eta$ with aspect weights $\omega(\phi\mid x)$. Then $\mathcal C_x(\eta)$ is nonincreasing in $\eta$ and satisfies
\[
\mathcal C_x(\eta)\le(1-\eta)\mathcal C_x(0).
\]%

\end{proposition}

Together, these results support the use of rubric responsiveness as a proxy for annotation faithfulness.
We next empirically examine how reweighting by AP-Contrast changes the training distribution and affects bias in learned rewards.

\section{Experiments}
\label{sec:results}

\subsection{Experimental Setup} 
\label{sec:setup}
\setcounter{topnumber}{2}

\paragraph{Training.}
We train on UltraFeedback~\citep{cui2023ultrafeedback}, which provides response ratings from GPT-4 for four evaluation aspects: helpfulness, honesty, instruction following, and truthfulness.
Both the annotation models and reward models use Qwen3-4B~\citep{qwen3technicalreport} with LoRA~\citep{hu2022lora} and are trained for one epoch. The two annotation models share a training set of $100$k ratings, while reward models use a separate set of $100$k ratings with no overlapping prompts.

Each model input contains the user instruction and a candidate response. The rubric-aware model and our reward model also receive the corresponding textual rubric; the rubric-blind annotation model omits it. Each rating is encoded as a single token, and the next-token cross-entropy loss is applied at that position. Prompt templates are in Appendix Table~\ref{tab:auditor-prompts}; further data and training details are provided in Appendices~\ref{app:datasets} and~\ref{app:exp}.

\paragraph{Baselines.}
We compare against three groups of baselines, using the table names below; implementation details appear in Appendix~\ref{app:baseline-inventory}.

\noindent $\bullet$ \textbf{References}:
Uniform weights assigns equal weight to every annotation in the training pool, providing a baseline for assessing the benefits of reweighting. Shuffled weights permutes our weights within each aspect, testing whether the gains arise from the information captured by AP-Contrast or from weight concentration alone.
Stratified shuffle permutes weights within groups defined jointly by evaluation aspect, source model, and response-length decile. By preserving each group's total weight, it tests whether AP-Contrast captures information useful for debiasing beyond superficial cues.

\noindent $\bullet$ \textbf{Explicit bias regularization}: we include a series of decorrelation baselines that penalize squared correlations between predicted rewards and response length (decorr (L)), format (decorr (F)), or both (decorr (L+F))~\citep{zhang2024formatbias}, as well as DIR, which reduces dependence on specified attributes in reward-model representations~\citep{li2026dir}.

\noindent $\bullet$ \textbf{Robust reward modeling}: Robust Reward Model training (RRM) augments training data~\citep{liu2025rrm}; Ensemble averages reward predictions~\citep{coste2024reward}; Fairness Regularization (FR) and Fairness Coefficient (FC) incorporate reward-allocation fairness into preference learning~\citep{ouyang-etal-2025-towards}.

The main tables report AP-Contrast with $\alpha\!=\!0.8$ and $T\!=\!0.15$, DIR with $\gamma\!=\!0.1$, and all decorr variants with $\lambda\!=\!0.5$. We provide additional decorr settings in Appendix Table~\ref{tab:debias-all} and sensitivity analyses of training budget and weighting hyperparameters in Appendix~\ref{app:sensitivity}.

We additionally compare with weighting strategies based on sample informativeness, including predictability and cross-aspect rating disagreement. These comparisons, together with several ablations of calibration and rubric semantics, are reported in Appendix~\ref{app:method-validation}.

\subsection{How Does Reweighting Affect the Training Distribution?} 
\label{sec:weight-analysis}

We first examine which responses receive more training weight by comparing the original and reweighted distributions.

\begin{figure}[!htb]
\centering
\includegraphics[width=\linewidth,height=0.58\textheight,keepaspectratio]{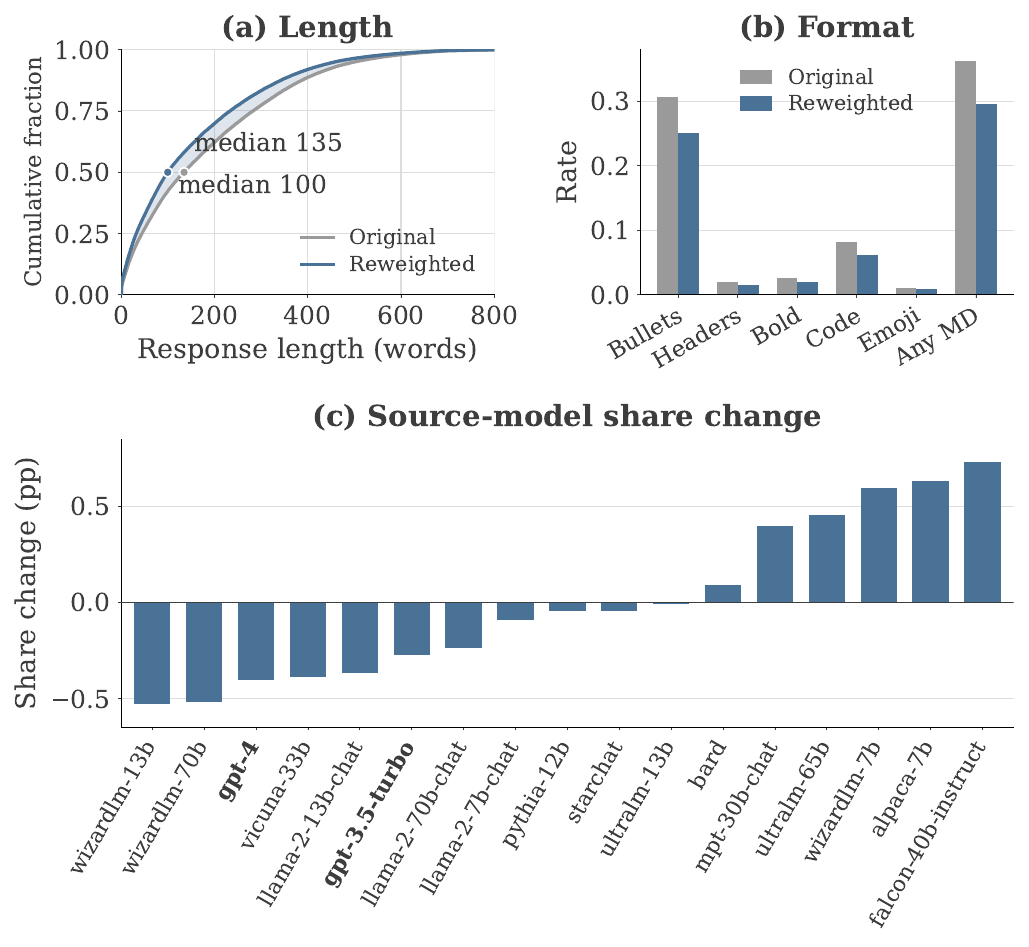}
\caption{Reweighting effects on the training distribution. (a) Response-length CDFs. (b) Prevalence of markdown features and emoji. (c) Changes in source-model weight shares (percentage points).}
\label{fig:weight-dist}
\end{figure}

Figure~\ref{fig:weight-dist} shows a \textbf{distributional shift} toward shorter responses and lower markdown prevalence.
Source-model shares also change, with both GPT-family sources receiving less weight.
These changes arise without explicit indicators of length, formatting, or source model in weight construction.

The analysis in Appendix Figure~\ref{fig:weight-mechanism} further shows that, after controlling for evaluation aspect and rating, longer responses and those from GPT-family models still receive lower weights.
Notably, formatting is associated with substantially lower weights for honesty and truthfulness, but has little association with weights for helpfulness.

To further investigate whether AP-Contrast serves as a useful proxy for annotation faithfulness, we conduct an \textbf{independent audit} using DeepSeek V4 Pro~\cite{xu2026deepseek} as an LLM judge. We sample annotations from each weight quartile, balancing the sample across ratings and aspects. For each annotation, the judge assesses whether the assigned rating is justified by the corresponding rubric and classifies the annotation as faithful, partially faithful, or unfaithful. Appendix~\ref{app:audit-protocol} provides further details on the sampling and evaluation procedures.

As shown in Table~\ref{tab:independent-audit}, the proportion of annotations rated as faithful generally increases across weight quartiles, providing empirical evidence that AP-Contrast is informative about annotation faithfulness, complementing the downstream performance improvements (Section~\ref{sec:judge-ability}).

\begin{table}[tbp]
\centering
\color{black}
\captionsetup{labelfont={color=black},textfont={color=black}}
\caption{Independent annotation audit using DeepSeek V4 Pro. Q1 and Q4 denote the lowest and highest weight quartiles, respectively. All results are percentages.}
\label{tab:independent-audit}
\tablestyle
\begin{tabular*}{\columnwidth}{@{\extracolsep{\fill}}lrrr@{}}
\toprule
Quartile & Faithful & Partially faithful & Unfaithful \\
\midrule
Q1 & 56.0 & 12.0 & 32.0 \\
Q2 & 52.5 & 22.5 & 25.0 \\
Q3 & 65.0 & 19.0 & 16.0 \\
Q4 & 69.5 & 14.5 & 16.0 \\
\bottomrule
\end{tabular*}
\end{table}

\subsection{Does Reweighting  Mitigate Reward Bias?}
\label{sec:bias}

\begin{table*}[t]
\centering
\caption{{RewardBench~2} judging accuracy
(\%). RewardBench~2 Overall is example-weighted, with only the accuracy component for Ties. Boldface and underlining mark the best and second-best values.}
\label{tab:capability-main}
\tablestyle
\setlength{\tabcolsep}{2.5pt}
\begin{tabular*}{\textwidth}{@{\extracolsep{\fill}}l*{7}{r}}
\toprule
Method & Factuality & Focus & Math & Precise IF & Safety & Ties & Overall \\
\midrule
\multicolumn{8}{@{}l}{\emph{Reference}} \\
Uniform weights & 52.84 & 74.95 & 68.31 & 30.63 & 63.56 & 77.45 & 62.25 \\
Shuffled weights & 57.89 & 69.90 & \textbf{71.04} & 36.25 & 62.22 & 77.45 & 62.63 \\
Stratified shuffle & 57.68 & 76.97 & 69.40 & 35.00 & 64.89 & 77.45 & 64.83 \\
\midrule
\multicolumn{8}{@{}l}{\emph{Explicit bias regularization}} \\
decorr (L) & 53.05 & 82.02 & \underline{70.49} & 36.25 & 61.56 & \underline{84.31} & 64.77 \\
decorr (F) & 52.21 & 76.97 & 69.95 & 36.88 & 61.33 & 80.39 & 62.95 \\
decorr (L+F) & 51.37 & \underline{82.22} & \underline{70.49} & 34.38 & 61.11 & \textbf{85.29} & 64.18 \\
DIR & 53.05 & 77.58 & \underline{70.49} & \textbf{41.88} & 64.22 & 76.47 & 64.29 \\
\midrule
\multicolumn{8}{@{}l}{\emph{Robust reward modeling}} \\
FR & \underline{60.63} & 72.73 & 67.21 & 33.12 & 64.67 & 77.45 & 64.02 \\
FC & 58.74 & 72.93 & 68.85 & 35.00 & \textbf{70.44} & 78.43 & \underline{65.36} \\
RRM & 57.05 & 79.80 & \underline{70.49} & 33.75 & 60.67 & 76.47 & 64.34 \\
Ensemble & 55.37 & 76.77 & 69.95 & 36.25 & 61.56 & 80.39 & 63.70 \\
\midrule
\textbf{AP-Contrast (ours)} & \textbf{65.05} & \textbf{82.63} & 69.40 & \underline{38.75} & \underline{68.67} & 75.49 & \textbf{69.33} \\
\bottomrule
\end{tabular*}

\end{table*}

We next examine the effects of reweighting on the trained reward model.
Specifically, we measure associations between the aspect-specific reward $s_\theta(x,\phi)$ and response length, markdown formatting, and source-model identity on a held-out set. We report the following \textbf{association measures}: (1) correlations with length and formatting after controlling for annotation ratings, (2) the adjusted reward difference between GPT-family and other sources, and (3) the proportion of reward variance explained by source-model identity after accounting for annotation ratings.
Detailed definitions of the metrics are provided in Appendix~\ref{app:evaluation-protocol}.
Since true response quality is unobserved, we interpret these residual associations as \textit{diagnostics of potential bias} rather than direct bias measurements, following prior work on statistical bias analysis~\citep{dubois2024length,huang2025calibration}.

Table~\ref{tab:debias-main} shows that our method reduces \textbf{all association measures without prespecifying the attributes}. While some baselines achieve larger reductions in length or formatting correlations, these gains do not consistently extend to source-model associations, and some methods even strengthen them. Comparisons with the randomly and stratified shuffled weights reference further support the effectiveness of AP-Contrast reweighting over random concentration of supervision.

\begin{figure}[!tb]
\centering
\includegraphics[width=0.96\linewidth,height=0.58\textheight,keepaspectratio]{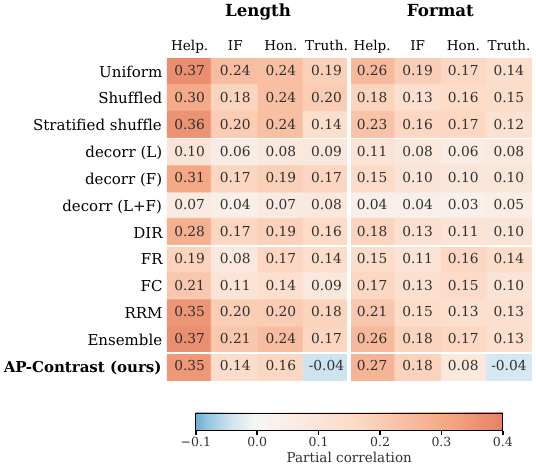}
\caption{Associations between predicted rewards and response attributes after controlling for annotated ratings. Columns correspond to helpfulness, instruction following, honesty, and truthfulness.}
\label{fig:bias-by-rubric}
\end{figure}

Our method also exhibits \textbf{selective reductions in residual associations across evaluation aspects} (Figure~\ref{fig:bias-by-rubric}).
Compared with baselines, which broadly suppress attribute correlations across aspects, our approach largely preserves the associations for \textit{helpfulness} while reducing those for \textit{truthfulness} to near zero.

One possible explanation is that organized formatting can contribute to helpfulness while providing limited evidence of factual accuracy, supporting the ability of our method to selectively reduce spurious correlations across evaluation aspects while preserving potentially legitimate associations.

\subsection{How Does Reweighting Affect Judging Accuracy?}
\label{sec:judge-ability}

We then assess whether the observed reductions in attribute dependence translate into improvements in judging capabilities, especially in the presence of misleading cues. Details of the evaluation benchmarks used in this subsection are provided in Appendix Table~\ref{tab:evaluation-data}.

\paragraph{Bias-focused evaluation.} We evaluate on JudgeBiasBench~\citep{zhou2026robustllmbasedjudgestaxonomic}, which rewrites preference pairs from HelpSteer3-Preference~\citep{wang2026helpsteerpreference} to test susceptibility to evaluation biases.
The modifications introduce superficial cues, such as verbosity and formatting, as well as identity cues, such as gender and race.

We report \textit{preference accuracy after rewriting} and the conditional \textit{flip rate}, the fraction of originally correct judgments reversed by rewriting.
These measure correctness on rewritten pairs and the stability of initially correct judgments.

Our method leads in five of the nine bias categories and achieves the highest overall accuracy and lowest flip rate (Table~\ref{tab:bias-accuracy}). Bootstrap confidence intervals indicate statistically significant accuracy gains over the baselines (Appendix Table~\ref{tab:judge-paired-comparisons}). These gains span multiple forms of misleading cues without tailoring to individual rewrite categories.
While targeted decorrelation also improves robustness in some categories, its gains are less consistent across rewrite types. These results demonstrate the broad and consistent debiasing performance of our approach.

\paragraph{General judging capability.} Table~\ref{tab:capability-main} reports domain-level and overall accuracy on {RewardBench~2}~\citep{malik2026rewardbench2advancingreward}. Results on {RM-Bench}~\citep{liu2024rmbenchbenchmarkingrewardmodels} are provided in Appendix Table~\ref{tab:capability}.

Our method achieves the highest overall accuracy on RewardBench~2 among the compared methods.
The domain breakdown reveals heterogeneous gains across evaluation domains, with improvements in factuality and focus, which require context-sensitive judgment beyond simple automatic checks.
Reweighting may reduce unwarranted credit for fluent, detailed, or well-formatted responses when these qualities mask factual errors or a failure to address the user's request, allowing the model to prioritize substantive quality in its judgments.

Together, these results suggest that reward models reweighted using AP-Contrast maintain or improve general judging ability and are particularly effective at distinguishing response quality in the presence of misleading cues.

\subsection{\texorpdfstring{Ablation and Efficiency Analysis}{Ablation and Efficiency Analysis}}
\label{sec:ablation-study}

We provide additional analyses that support the design choices and data efficiency of AP-Contrast.

\paragraph{Ablations.}
To assess the contributions of calibration and rubric semantics, we evaluate two ablations that remove percentile calibration or replace textual rubrics with aspect identifiers. Both variants are less robust to superficial cues and have lower judging ability than the full model (Appendix Table~\ref{tab:method-validation}).

\paragraph{Efficiency.}
To assess the benefit of allocating annotations and computation resources to auditing, we compare AP-Contrast with a uniformly weighted reward model whose training pool also includes the annotations used for auditor training. AP-Contrast achieves better judging ability under the same total annotation budget (Appendix Table~\ref{tab:data-efficiency}). While auditing incurs additional computation, its one-time cost can be amortized by reusing the weights across reward-model backbones and training configurations. The observed gains thus support this computational trade-off, particularly when the weights are reused.

\raggedbottom
\section{Conclusion}
\label{sec:conclusion}

We address reward-model bias by auditing the annotation process underlying multi-aspect feedback. We introduce AP-Contrast to measure the predictive contribution of evaluation rubrics and use this signal to reweight existing supervision. By exploiting the structure of multi-aspect annotations, our approach supports reward-model debiasing without prespecifying nuisance attributes. Empirical experiments show reduced associations with multiple superficial attributes, robustness to misleading response rewrites, and improved general judging performance.

Future work could explore how to audit other forms of finer-grained feedback, such as textual critiques and process-level supervision, or adapt faithfulness auditing to scalar ratings and pairwise preferences when aspect-level annotations are unavailable. Additionally, end-to-end policy optimization could further reveal how the resulting reward models influence policy behavior.

\raggedbottom

\section*{Limitations}

First, the current formulation targets multi-aspect feedback with explicit evaluation criteria. Extending it to single-aspect ratings or preferences without criterion descriptions requires additional design. Second, AP-Contrast measures rubric informativeness for rating prediction and does not necessarily imply annotation faithfulness. Faithful ratings may agree across legitimately correlated aspects and receive low contrast. Soft reweighting retains such annotations, but does not eliminate this ambiguity.
Beyond these data requirements, our method also depends on the annotation models' rubric understanding and predictive accuracy. Whether stronger annotation models and clearer rubric descriptions improve the weights remains to be explored.

\section*{Ethical Considerations}

Our method aims to reduce reliance on spurious cues in reward modeling, but it does not guarantee fairness or safety. Biases or prediction errors in the annotation models may affect the resulting training weights, potentially downweighting valid feedback from underrepresented perspectives. Downstream use therefore requires validation in the intended application context, including assessment of performance across relevant user groups.

\FloatBarrier
\newpage
\bibliography{references}

@inproceedings{park2024rdpo,
    title = "Disentangling Length from Quality in Direct Preference Optimization",
    author = "Park, Ryan  and
      Rafailov, Rafael  and
      Ermon, Stefano  and
      Finn, Chelsea",
    editor = "Ku, Lun-Wei  and
      Martins, Andre  and
      Srikumar, Vivek",
    booktitle = "Findings of the Association for Computational Linguistics: ACL 2024",
    month = aug,
    year = "2024",
    address = "Bangkok, Thailand",
    publisher = "Association for Computational Linguistics",
    url = "https://aclanthology.org/2024.findings-acl.297/",
    doi = "10.18653/v1/2024.findings-acl.297",
    pages = "4998--5017"
}

@inproceedings{
li2026dir,
title={Eliminating Inductive Bias in Reward Models with Information-Theoretic Guidance},
author={Zhuo Li and Pengyu Cheng and Zhechao Yu and Feifei Tong and Anningzhe Gao and Tsung-Hui Chang and Xiang Wan and Erchao Zhao and Xiaoxi Jiang and Guanjun Jiang},
booktitle={The Fourteenth International Conference on Learning Representations},
year={2026},
url={https://openreview.net/forum?id=57YfUhcYXd}
}

@inproceedings{
huang2025calibration,
title={Post-hoc Reward Calibration: A Case Study on Length Bias},
author={Zeyu Huang and Zihan Qiu and Zili Wang and Edoardo Ponti and Ivan Titov},
booktitle={The Thirteenth International Conference on Learning Representations},
year={2025},
url={https://openreview.net/forum?id=Iu8RytBaji}
}

@inproceedings{zhang2024formatbias,
    title = "From Lists to Emojis: How Format Bias Affects Model Alignment",
    author = "Zhang, Xuanchang  and
      Xiong, Wei  and
      Chen, Lichang  and
      Zhou, Tianyi  and
      Huang, Heng  and
      Zhang, Tong",
    editor = "Che, Wanxiang  and
      Nabende, Joyce  and
      Shutova, Ekaterina  and
      Pilehvar, Mohammad Taher",
    booktitle = "Proceedings of the 63rd Annual Meeting of the Association for Computational Linguistics (Volume 1: Long Papers)",
    month = jul,
    year = "2025",
    address = "Vienna, Austria",
    publisher = "Association for Computational Linguistics",
    url = "https://aclanthology.org/2025.acl-long.1308/",
    doi = "10.18653/v1/2025.acl-long.1308",
    pages = "26940--26961",
    ISBN = "979-8-89176-251-0"
}

@inproceedings{swayamdipta2020dataset,
    title = "Dataset Cartography: Mapping and Diagnosing Datasets with Training Dynamics",
    author = "Swayamdipta, Swabha  and
      Schwartz, Roy  and
      Lourie, Nicholas  and
      Wang, Yizhong  and
      Hajishirzi, Hannaneh  and
      Smith, Noah A.  and
      Choi, Yejin",
    editor = "Webber, Bonnie  and
      Cohn, Trevor  and
      He, Yulan  and
      Liu, Yang",
    booktitle = "Proceedings of the 2020 Conference on Empirical Methods in Natural Language Processing (EMNLP)",
    month = nov,
    year = "2020",
    address = "Online",
    publisher = "Association for Computational Linguistics",
    url = "https://aclanthology.org/2020.emnlp-main.746/",
    doi = "10.18653/v1/2020.emnlp-main.746",
    pages = "9275--9293"
}

@inproceedings{pruthi2020tracin,
 author = {Pruthi, Garima and Liu, Frederick and Kale, Satyen and Sundararajan, Mukund},
 booktitle = {Advances in Neural Information Processing Systems},
 editor = {H. Larochelle and M. Ranzato and R. Hadsell and M.F. Balcan and H. Lin},
 pages = {19920--19930},
 publisher = {Curran Associates, Inc.},
 title = {Estimating Training Data Influence by Tracing Gradient Descent},
 url = {https://proceedings.neurips.cc/paper_files/paper/2020/file/e6385d39ec9394f2f3a354d9d2b88eec-Paper.pdf},
 volume = {33},
 year = {2020}
}

@inproceedings{cui2023ultrafeedback,
author = {Cui, Ganqu and Yuan, Lifan and Ding, Ning and Yao, Guanming and He, Bingxiang and Zhu, Wei and Ni, Yuan and Xie, Guotong and Xie, Ruobing and Lin, Yankai and Liu, Zhiyuan and Sun, Maosong},
title = {{UltraFeedback}: boosting language models with scaled {AI} feedback},
year = {2024},
publisher = {JMLR.org},
booktitle = {Proceedings of the 41st International Conference on Machine Learning},
articleno = {384},
numpages = {23},
location = {Vienna, Austria},
series = {ICML'24}
}

@inproceedings{
singhal2023long,
title={A Long Way to Go: Investigating Length Correlations in {RLHF}},
author={Prasann Singhal and Tanya Goyal and Jiacheng Xu and Greg Durrett},
booktitle={First Conference on Language Modeling},
year={2024},
url={https://openreview.net/forum?id=G8LaO1P0xv}
}

@inproceedings{
shen2023loose,
title={Loose lips sink ships: Mitigating Length Bias in Reinforcement Learning from Human Feedback},
author={Wei Shen and Rui Zheng and Wenyu Zhan and Jun Zhao and Shihan Dou and Tao Gui and Qi Zhang and Xuanjing Huang},
booktitle={The 2023 Conference on Empirical Methods in Natural Language Processing},
year={2023},
url={https://openreview.net/forum?id=qq6ctdUwCX}
}

@inproceedings{
sharma2024sycophancy,
title={Towards Understanding Sycophancy in Language Models},
author={Mrinank Sharma and Meg Tong and Tomasz Korbak and David Duvenaud and Amanda Askell and Samuel R. Bowman and Esin DURMUS and Zac Hatfield-Dodds and Scott R Johnston and Shauna M Kravec and Timothy Maxwell and Sam McCandlish and Kamal Ndousse and Oliver Rausch and Nicholas Schiefer and Da Yan and Miranda Zhang and Ethan Perez},
booktitle={The Twelfth International Conference on Learning Representations},
year={2024},
url={https://openreview.net/forum?id=tvhaxkMKAn}
}

@inproceedings{
hosking2024human,
title={Human Feedback is not Gold Standard},
author={Tom Hosking and Phil Blunsom and Max Bartolo},
booktitle={The Twelfth International Conference on Learning Representations},
year={2024},
url={https://openreview.net/forum?id=7W3GLNImfS}
}

@inproceedings{wu2025style,
    title = "Style Over Substance: Evaluation Biases for Large Language Models",
    author = "Wu, Minghao  and
      Aji, Alham Fikri",
    editor = "Rambow, Owen  and
      Wanner, Leo  and
      Apidianaki, Marianna  and
      Al-Khalifa, Hend  and
      Eugenio, Barbara Di  and
      Schockaert, Steven",
    booktitle = "Proceedings of the 31st International Conference on Computational Linguistics",
    month = jan,
    year = "2025",
    address = "Abu Dhabi, UAE",
    publisher = "Association for Computational Linguistics",
    url = "https://aclanthology.org/2025.coling-main.21/",
    pages = "297--312"
}

@inproceedings{zheng2023judging,
author = {Zheng, Lianmin and Chiang, Wei-Lin and Sheng, Ying and Zhuang, Siyuan and Wu, Zhanghao and Zhuang, Yonghao and Lin, Zi and Li, Zhuohan and Li, Dacheng and Xing, Eric P. and Zhang, Hao and Gonzalez, Joseph E. and Stoica, Ion},
title = {Judging {LLM}-as-a-judge with {MT}-bench and {C}hatbot {A}rena},
year = {2023},
publisher = {Curran Associates Inc.},
address = {Red Hook, NY, USA},
booktitle = {Proceedings of the 37th International Conference on Neural Information Processing Systems},
articleno = {2020},
numpages = {29},
location = {New Orleans, LA, USA},
series = {NIPS '23}
}

@misc{wang2024secretsrlhflargelanguage,
      title={Secrets of {RLHF} in Large Language Models Part {II}: Reward Modeling}, 
      author={Binghai Wang and Rui Zheng and Lu Chen and Yan Liu and Shihan Dou and Caishuang Huang and Wei Shen and Senjie Jin and Enyu Zhou and Chenyu Shi and Songyang Gao and Nuo Xu and Yuhao Zhou and Xiaoran Fan and Zhiheng Xi and Jun Zhao and Xiao Wang and Tao Ji and Hang Yan and Lixing Shen and Zhan Chen and Tao Gui and Qi Zhang and Xipeng Qiu and Xuanjing Huang and Zuxuan Wu and Yu-Gang Jiang},
      year={2024},
      eprint={2401.06080},
      archivePrefix={arXiv},
      primaryClass={cs.AI},
      url={https://arxiv.org/abs/2401.06080}, 
}

@inproceedings{zhao-etal-2026-bias,
    title = "Bias Fitting to Mitigate Length Bias of Reward Model in {RLHF}",
    author = "Zhao, Kangwen  and
      Cai, Jianfeng  and
      Zhu, Jinhua  and
      Sun, Ruopei  and
      Xue, Dongyun  and
      Zhou, Wengang  and
      Li, Li  and
      Li, Houqiang",
    editor = "Liakata, Maria  and
      Moreira, Viviane P.  and
      Zhang, Jiajun  and
      Jurgens, David",
    booktitle = "Proceedings of the 64th Annual Meeting of the {A}ssociation for {C}omputational {L}inguistics (Volume 1: Long Papers)",
    month = jul,
    year = "2026",
    address = "San Diego, California, United States",
    publisher = "Association for Computational Linguistics",
    url = "https://aclanthology.org/2026.acl-long.133/",
    doi = "10.18653/v1/2026.acl-long.133",
    pages = "2912--2927",
    ISBN = "979-8-89176-390-6"
}

@inproceedings{
fein2026one,
title={One Bias After Another: Mechanistic Reward Shaping and Persistent Biases in Language Reward Models},
author={Daniel Fein and Max Lamparth and Violet Xiang and Mykel Kochenderfer and Nick Haber},
booktitle={Forty-third International Conference on Machine Learning},
year={2026},
url={https://openreview.net/forum?id=20c6jemABm}
}

@misc{qi2026difficultybasedpreferencedataselection,
      title={Difficulty-Based Preference Data Selection by {DPO} Implicit Reward Gap}, 
      author={Xuan Qi and Rongwu Xu and Zhijing Jin},
      year={2026},
      eprint={2508.04149},
      archivePrefix={arXiv},
      primaryClass={cs.CL},
      url={https://arxiv.org/abs/2508.04149}, 
}

@inproceedings{
lin2026activedpo,
title={Active{DPO}: Active Direct Preference Optimization for Sample-Efficient Alignment},
author={Xiaoqiang Lin and Arun Verma and Zhongxiang Dai and Daniela Rus and See-Kiong Ng and Bryan Kian Hsiang Low},
booktitle={The Fourteenth International Conference on Learning Representations},
year={2026},
url={https://openreview.net/forum?id=RD4XgyVyGh}
}

@article{nisbett1977halo,
  title={The halo effect: Evidence for unconscious alteration of judgments.},
  author={Nisbett, Richard E and Wilson, Timothy D},
  journal={Journal of personality and social psychology},
  volume={35},
  number={4},
  pages={250},
  year={1977},
  publisher={American Psychological Association}
}

@article{zhang2026complexfeedback,
  doi = {10.20944/preprints202608.0674.v1},
  url = {https://doi.org/10.20944/preprints202608.0674.v1},
  year = {2026},
  month = {August},
  publisher = {Preprints},
  author = {Lijinghua Zhang and Liner Xiang and Wenbo Zhang and Yiran Zheng and Hengrui Cai},
  title = {Large Language Model Alignment with Complex Feedback: A Survey},
  journal = {Preprints}
}

@inproceedings{
liu2025rrm,
title={{RRM}: Robust Reward Model Training Mitigates Reward Hacking},
author={Tianqi Liu and Wei Xiong and Jie Ren and Lichang Chen and Junru Wu and Rishabh Joshi and Yang Gao and Jiaming Shen and Zhen Qin and Tianhe Yu and Daniel Sohn and Anastasia Makarova and Jeremiah Zhe Liu and Yuan Liu and Bilal Piot and Abe Ittycheriah and Aviral Kumar and Mohammad Saleh},
booktitle={The Thirteenth International Conference on Learning Representations},
year={2025},
url={https://openreview.net/forum?id=88AS5MQnmC}
}

@inproceedings{
srivastava2026robust,
title={Robust Reward Modeling via Causal Rubrics},
author={Pragya Srivastava and Harman Singh and Rahul Madhavan and Gandharv Patil and Sravanti Addepalli and Arun Suggala and Rengarajan Aravamudhan and Soumya Sharma and Anirban Laha and Aravindan Raghuveer and Karthikeyan Shanmugam and Doina Precup},
booktitle={The Fourteenth International Conference on Learning Representations},
year={2026},
url={https://openreview.net/forum?id=oP99JQiDYp}
}

@inproceedings{
wu2023finegrained,
title={Fine-Grained Human Feedback Gives Better Rewards for Language Model Training},
author={Zeqiu Wu and Yushi Hu and Weijia Shi and Nouha Dziri and Alane Suhr and Prithviraj Ammanabrolu and Noah A. Smith and Mari Ostendorf and Hannaneh Hajishirzi},
booktitle={Thirty-seventh Conference on Neural Information Processing Systems},
year={2023},
url={https://openreview.net/forum?id=CSbGXyCswu}
}

@inproceedings{
gunjal2025rubrics,
title={Rubrics as Rewards: Reinforcement Learning Beyond Verifiable Domains},
author={Anisha Gunjal and Anthony Wang and Elaine Lau and Vaskar Nath and Yunzhong He and Bing Liu and Sean M. Hendryx},
booktitle={The Fourteenth International Conference on Learning Representations},
year={2026},
url={https://openreview.net/forum?id=c1bTcrDmt4}
}

@inproceedings{
viswanathan2025checklists,
title={Checklists Are Better Than Reward Models For Aligning Language Models},
author={Vijay Viswanathan and Yanchao Sun and Xiang Kong and Meng Cao and Graham Neubig and Tongshuang Wu},
booktitle={The Thirty-ninth Annual Conference on Neural Information Processing Systems},
year={2025},
url={https://openreview.net/forum?id=RPRqKhjrr6}
}

@inproceedings{chen2024odin,
author = {Chen, Lichang and Zhu, Chen and Chen, Jiuhai and Soselia, Davit and Zhou, Tianyi and Goldstein, Tom and Huang, Heng and Shoeybi, Mohammad and Catanzaro, Bryan},
title = {{ODIN}: disentangled reward mitigates hacking in {RLHF}},
year = {2024},
publisher = {JMLR.org},
booktitle = {Proceedings of the 41st International Conference on Machine Learning},
articleno = {312},
numpages = {18},
location = {Vienna, Austria},
series = {ICML'24}
}

@inproceedings{
coste2024reward,
title={Reward Model Ensembles Help Mitigate Overoptimization},
author={Thomas Coste and Usman Anwar and Robert Kirk and David Krueger},
booktitle={The Twelfth International Conference on Learning Representations},
year={2024},
url={https://openreview.net/forum?id=dcjtMYkpXx}
}

@InProceedings{ghorbani2019data,
  title = 	 {Data Shapley: Equitable Valuation of Data for Machine Learning},
  author =       {Ghorbani, Amirata and Zou, James},
  booktitle = 	 {Proceedings of the 36th International Conference on Machine Learning},
  pages = 	 {2242--2251},
  year = 	 {2019},
  editor = 	 {Chaudhuri, Kamalika and Salakhutdinov, Ruslan},
  volume = 	 {97},
  series = 	 {Proceedings of Machine Learning Research},
  month = 	 {09--15 Jun},
  publisher =    {PMLR},
  url = 	 {https://proceedings.mlr.press/v97/ghorbani19c.html}
}

@inproceedings{
paul2021deep,
title={Deep Learning on a Data Diet: Finding Important Examples Early in Training},
author={Mansheej Paul and Surya Ganguli and Gintare Karolina Dziugaite},
booktitle={Advances in Neural Information Processing Systems},
editor={A. Beygelzimer and Y. Dauphin and P. Liang and J. Wortman Vaughan},
year={2021},
url={https://openreview.net/forum?id=Uj7pF-D-YvT}
}

@inproceedings{
malik2026rewardbench2advancingreward,
title={{RewardBench} 2: Advancing Reward Model Evaluation},
author={Saumya Malik and Valentina Pyatkin and Sander Land and Jacob Morrison and Noah A. Smith and Hannaneh Hajishirzi and Nathan Lambert},
booktitle={The Fourteenth International Conference on Learning Representations},
year={2026},
url={https://openreview.net/forum?id=fb0G86Dewb}
}

@inproceedings{
liu2024rmbenchbenchmarkingrewardmodels,
title={{RM}-Bench: Benchmarking Reward Models of Language Models with Subtlety and Style},
author={Yantao Liu and Zijun Yao and Rui Min and Yixin Cao and Lei Hou and Juanzi Li},
booktitle={The Thirteenth International Conference on Learning Representations},
year={2025},
url={https://openreview.net/forum?id=QEHrmQPBdd}
}

@inproceedings{
lamparth2026reward,
title={Reward Bias Substitution: Single-Axis Mitigations Shift Optimization Pressure},
author={Max Lamparth and Daniel Fein and Andreas Haupt and Marcel Hussing and Mykel Kochenderfer},
booktitle={RLEval: Methods and Reinforcement Learning Environments for Evaluating AI Agents},
year={2026},
url={https://openreview.net/forum?id=9I5MzEE6Kq}
}

@article{
kaufmann2025a,
title={A Survey of Reinforcement Learning from Human Feedback},
author={Timo Kaufmann and Paul Weng and Viktor Bengs and Eyke H{\"u}llermeier},
journal={Transactions on Machine Learning Research},
issn={2835-8856},
year={2025},
url={https://openreview.net/forum?id=f7OkIurx4b},
note={Survey Certification}
}

@article{reber1999effects,
  title={Effects of perceptual fluency on judgments of truth},
  author={Reber, Rolf and Schwarz, Norbert},
  journal={Consciousness and cognition},
  volume={8},
  number={3},
  pages={338--342},
  year={1999},
  publisher={Elsevier}
}

@article{oppenheimer2006consequences,
  title={Consequences of erudite vernacular utilized irrespective of necessity: Problems with using long words needlessly},
  author={Oppenheimer, Daniel M},
  journal={Applied Cognitive Psychology: The Official Journal of the Society for Applied Research in Memory and Cognition},
  volume={20},
  number={2},
  pages={139--156},
  year={2006},
  publisher={Wiley Online Library}
}

@misc{ng2025debiasingrewardmodelsrepresentation,
      title={Debiasing Reward Models by Representation Learning with Guarantees}, 
      author={Ignavier Ng and Patrick Blöbaum and Siddharth Bhandari and Kun Zhang and Shiva Kasiviswanathan},
      year={2025},
      eprint={2510.23751},
      archivePrefix={arXiv},
      primaryClass={cs.LG},
      url={https://arxiv.org/abs/2510.23751}, 
}

@misc{shinoda2026intervention,
      title={Debiasing Reward Models via Causally Motivated Inference-Time Intervention}, 
      author={Kazutoshi Shinoda and Kosuke Nishida and Kyosuke Nishida},
      year={2026},
      eprint={2604.27495},
      archivePrefix={arXiv},
      primaryClass={cs.CL},
      url={https://arxiv.org/abs/2604.27495}, 
}

@misc{sun2026steerrm,
      title={{SteerRM}: Debiasing Reward Models via Sparse Autoencoders}, 
      author={Mengyuan Sun and Zhuohao Yu and Weizheng Gu and Shikun Zhang and Wei Ye},
      year={2026},
      eprint={2603.12795},
      archivePrefix={arXiv},
      primaryClass={cs.CL},
      url={https://arxiv.org/abs/2603.12795}, 
}

@inproceedings{
duan2026bnrm,
title={Mitigating Reward Hacking in {RLHF} via {Bayesian} Non-negative Reward Modeling},
author={Zhibin Duan and Guowei Rong and Zhuo Li and Bo Chen and Mingyuan Zhou and Dandan Guo},
booktitle={Forty-third International Conference on Machine Learning},
year={2026},
url={https://openreview.net/forum?id=DfhMMHXDuu}
}

@article{
anugraha2025r3,
title={R3: Robust Rubric-Agnostic Reward Models},
author={David Anugraha and Zilu Tang and Lester James Validad Miranda and Hanyang Zhao and Shou-Yi Hung and Mohammad Rifqi Farhansyah and Garry Kuwanto and Derry Tanti Wijaya and Genta Indra Winata},
journal={Transactions on Machine Learning Research},
issn={2835-8856},
year={2026},
url={https://openreview.net/forum?id=UVMCee4JOJ},
note={}
}

@misc{wang2025causalrewards,
      title={Beyond Reward Hacking: Causal Rewards for Large Language Model Alignment}, 
      author={Chaoqi Wang and Zhuokai Zhao and Yibo Jiang and Zhaorun Chen and Chen Zhu and Yuxin Chen and Jiayi Liu and Lizhu Zhang and Xiangjun Fan and Hao Ma and Sinong Wang},
      year={2025},
      eprint={2501.09620},
      archivePrefix={arXiv},
      primaryClass={cs.LG},
      url={https://arxiv.org/abs/2501.09620}, 
}

@inproceedings{
yang2026factoredcausal,
title={Factored Causal Representation Learning for Robust Reward Modeling in {RLHF}},
author={Yupei Yang and Lin Yang and Wanxi Deng and Lin Qu and Fan Feng and Biwei Huang and Shikui Tu and Lei Xu},
booktitle={Forty-third International Conference on Machine Learning},
year={2026},
url={https://openreview.net/forum?id=CwNItJ07ew}
}

@misc{shen2026rrd,
      title={Rethinking Rubric Generation for Improving {LLM} Judge and Reward Modeling for Open-ended Tasks}, 
      author={William F. Shen and Xinchi Qiu and Chenxi Whitehouse and Lisa Alazraki and Shashwat Goel and Francesco Barbieri and Timon Willi and Akhil Mathur and Ilias Leontiadis},
      year={2026},
      eprint={2602.05125},
      archivePrefix={arXiv},
      primaryClass={cs.LG},
      url={https://arxiv.org/abs/2602.05125}, 
}

@article{pearl2009causal,
  author = {Pearl, Judea},
  title = {Causal inference in statistics: An overview},
  journal = {Statistics Surveys},
  volume = {3},
  pages = {96--146},
  year = {2009},
  doi = {10.1214/09-SS057}
}

@article{ay2008information,
  title={Information flows in causal networks},
  author={Ay, Nihat and Polani, Daniel},
  journal={Advances in complex systems},
  volume={11},
  number={01},
  pages={17--41},
  year={2008},
  publisher={World Scientific}
}

@article{janzing2013quantifying,
  title={Quantifying causal influences},
  author={Janzing, Dominik and Balduzzi, David and Grosse-Wentrup, Moritz and Sch{\"o}lkopf, Bernhard},
  journal={The Annals of Statistics},
  volume={41},
  number={5},
  pages={2324--2358},
  year={2013},
  publisher={Institute of Mathematical Statistics [etc.]}
}

@article{zhou2026robustllmbasedjudgestaxonomic,
  title={Toward robust {LLM}-based judges: taxonomic bias evaluation and debiasing optimization},
  author={Zhou, Hongli and Huang, Hui and Zhang, Rui and Chen, Kehai and Xu, Bing and Zhu, Conghui and Zhao, Tiejun and Yang, Muyun},
  journal={Information Fusion},
  pages={104801},
  year={2026},
  publisher={Elsevier}
}

@inproceedings{ouyang-etal-2025-towards,
    title = "Towards Reward Fairness in {RLHF}: From a Resource Allocation Perspective",
    author = "Ouyang, Sheng  and
      Hu, Yulan  and
      Chen, Ge  and
      Li, Qingyang  and
      Zhang, Fuzheng  and
      Liu, Yong",
    editor = "Che, Wanxiang  and
      Nabende, Joyce  and
      Shutova, Ekaterina  and
      Pilehvar, Mohammad Taher",
    booktitle = "Proceedings of the 63rd Annual Meeting of the Association for Computational Linguistics (Volume 1: Long Papers)",
    month = jul,
    year = "2025",
    address = "Vienna, Austria",
    publisher = "Association for Computational Linguistics",
    url = "https://aclanthology.org/2025.acl-long.163/",
    doi = "10.18653/v1/2025.acl-long.163",
    pages = "3247--3259",
    ISBN = "979-8-89176-251-0"
}

@inproceedings{wang2026helpsteerpreference,
 author = {Wang, Zhilin and Zeng, Jiaqi and Delalleau, Olivier and Shin, Hoo-Chang and Soares, Felipe and Bukharin, Alexander and Evans, Ellie and Dong, Yi and Kuchaiev, Oleksii},
 booktitle = {Advances in Neural Information Processing Systems},
 doi = {10.52202/085713-1448},
 editor = {D. Belgrave and C. Zhang and H. Lin and R. Pascanu and P. Koniusz and M. Ghassemi and N. Chen},
 pages = {},
 publisher = {Curran Associates, Inc.},
 title = {{HelpSteer3-Preference}: Open Human-Annotated Preference Data across Diverse Tasks and Languages},
 url = {https://proceedings.neurips.cc/paper_files/paper/2025/file/3e0271cf7df2cdb3b91565ad1f525f3a-Paper-Datasets_and_Benchmarks_Track.pdf},
 volume = {38, Main Conference},
 year = {2025}
}

@inproceedings{
zhang2026bradleyterry,
title={Bradley-Terry and Multi-Objective Reward Modeling Are Complementary},
author={Zhiwei Zhang and Hui Liu and Xiaomin Li and Zhenwei Dai and Jingying Zeng and Fali Wang and Minhua Lin and Ramraj Chandradevan and Linlin Wu and Zhen Li and Chen Luo and Zongyu Wu and Xianfeng Tang and Qi He and Suhang Wang},
booktitle={The Fourteenth International Conference on Learning Representations},
year={2026},
url={https://openreview.net/forum?id=3QHKJcwnpb}
}

@misc{qwen3technicalreport,
      title={Qwen3 Technical Report}, 
      author={An Yang and Anfeng Li and Baosong Yang and Beichen Zhang and Binyuan Hui and Bo Zheng and Bowen Yu and Chang Gao and Chengen Huang and Chenxu Lv and Chujie Zheng and Dayiheng Liu and Fan Zhou and Fei Huang and Feng Hu and Hao Ge and Haoran Wei and Huan Lin and Jialong Tang and Jian Yang and Jianhong Tu and Jianwei Zhang and Jianxin Yang and Jiaxi Yang and Jing Zhou and Jingren Zhou and Junyang Lin and Kai Dang and Keqin Bao and Kexin Yang and Le Yu and Lianghao Deng and Mei Li and Mingfeng Xue and Mingze Li and Pei Zhang and Peng Wang and Qin Zhu and Rui Men and Ruize Gao and Shixuan Liu and Shuang Luo and Tianhao Li and Tianyi Tang and Wenbiao Yin and Xingzhang Ren and Xinyu Wang and Xinyu Zhang and Xuancheng Ren and Yang Fan and Yang Su and Yichang Zhang and Yinger Zhang and Yu Wan and Yuqiong Liu and Zekun Wang and Zeyu Cui and Zhenru Zhang and Zhipeng Zhou and Zihan Qiu},
      year={2025},
      eprint={2505.09388},
      archivePrefix={arXiv},
      primaryClass={cs.CL},
      url={https://arxiv.org/abs/2505.09388}, 
}

@inproceedings{
hu2022lora,
title={Lo{RA}: Low-Rank Adaptation of Large Language Models},
author={Edward J Hu and Yelong Shen and Phillip Wallis and Zeyuan Allen-Zhu and Yuanzhi Li and Shean Wang and Lu Wang and Weizhu Chen},
booktitle={International Conference on Learning Representations},
year={2022},
url={https://openreview.net/forum?id=nZeVKeeFYf9}
}

@article{xu2026deepseek,
  title={Deepseek-v4: Towards highly efficient million-token context intelligence},
  author={Xu, Anyi and Lin, Bangcai and Xue, Bing and Wang, Bingxuan and Xu, Bingzheng and Wu, Bochao and Zhang, Bowei and Lin, Chaofan and Dong, Chen and Ling, Chenchen and others},
  journal={arXiv preprint arXiv:2606.19348},
  year={2026}
}

@article{nam2020learning,
  title={Learning from failure: De-biasing classifier from biased classifier},
  author={Nam, Junhyun and Cha, Hyuntak and Ahn, Sungsoo and Lee, Jaeho and Shin, Jinwoo},
  journal={Advances in Neural Information Processing Systems},
  volume={33},
  pages={20673--20684},
  year={2020}
}

@inproceedings{mindermann2022prioritized,
  title={Prioritized training on points that are learnable, worth learning, and not yet learnt},
  author={Mindermann, S{\"o}ren and Brauner, Jan M and Razzak, Muhammed T and Sharma, Mrinank and Kirsch, Andreas and Xu, Winnie and H{\"o}ltgen, Benedikt and Gomez, Aidan N and Morisot, Adrien and Farquhar, Sebastian and others},
  booktitle={International Conference on Machine Learning},
  pages={15630--15649},
  year={2022},
  organization={PMLR}
}

@inproceedings{titov-mcdonald-2008-joint,
    title = "A Joint Model of Text and Aspect Ratings for Sentiment Summarization",
    author = "Titov, Ivan  and
      McDonald, Ryan",
    booktitle = "Proceedings of {ACL}-08: {HLT}",
    month = jun,
    year = "2008",
    address = "Columbus, Ohio",
    publisher = "Association for Computational Linguistics",
    url = "https://aclanthology.org/P08-1036/",
    pages = "308--316"
}

@article{xu2019failure,
  title={A failure of aspect sentiment classifiers and an adaptive re-weighting solution},
  author={Xu, Hu and Liu, Bing and Shu, Lei and Yu, Philip S},
  journal={arXiv preprint arXiv:1911.01460},
  year={2019}
}

@inproceedings{liang2021enhancing,
  title={Enhancing aspect-based sentiment analysis with supervised contrastive learning},
  author={Liang, Bin and Luo, Wangda and Li, Xiang and Gui, Lin and Yang, Min and Yu, Xiaoqi and Xu, Ruifeng},
  booktitle={Proceedings of the 30th ACM international conference on information \& knowledge management},
  pages={3242--3247},
  year={2021}
}

@inproceedings{cao2022aspect,
  title={Aspect is not you need: No-aspect differential sentiment framework for aspect-based sentiment analysis},
  author={Cao, Jiahao and Liu, Rui and Peng, Huailiang and Jiang, Lei and Bai, Xu},
  booktitle={Proceedings of the 2022 Conference of the North American Chapter of the Association for Computational Linguistics: Human Language Technologies},
  pages={1599--1609},
  year={2022}
}

@article{dubois2024length,
  title={Length-controlled {AlpacaEval}: A simple way to debias automatic evaluators},
  author={Dubois, Yann and Galambosi, Bal{\'a}zs and Liang, Percy and Hashimoto, Tatsunori B},
  journal={arXiv preprint arXiv:2404.04475},
  year={2024}
}

\newpage
\appendix
\renewcommand{\topfraction}{0.9}
\renewcommand{\dbltopfraction}{0.9}
\renewcommand{\textfraction}{0.08}
\renewcommand{\floatpagefraction}{0.7}
\renewcommand{\dblfloatpagefraction}{0.7}
\setcounter{topnumber}{3}
\setcounter{dbltopnumber}{3}
\setcounter{totalnumber}{5}
\makeatletter
\setlength{\@fptop}{0pt}
\setlength{\@dblfptop}{0pt}
\setlength{\@fpsep}{18pt}
\setlength{\@dblfpsep}{18pt}
\makeatother

\setcounter{figure}{0}
\setcounter{table}{0}
\renewcommand{\thefigure}{A.\arabic{figure}}
\renewcommand{\thetable}{A.\arabic{table}}
\renewcommand{\theHfigure}{appendix.\arabic{figure}}
\renewcommand{\theHtable}{appendix.\arabic{table}}

\setcounter{algorithm}{0}
\renewcommand{\thealgorithm}{A.\arabic{algorithm}}
\providecommand{\theHalgorithm}{}
\renewcommand{\theHalgorithm}{appendix.\arabic{algorithm}}

\etocdepthtag.toc{appendix}

\raggedbottom
\begingroup
\small
\setlength{\parskip}{0pt}
\etocstandardlines
\etocsettagdepth{main}{none}
\etocsettagdepth{appendix}{subsection}
\etocsetnexttocdepth{subsection}
\etocsettocstyle{\section*{Table of Contents}}{}
\tableofcontents
\endgroup

\section{Proofs and Theoretical Details}
\label{app:proofs}

\subsection{Identification under Assumption~\ref{ass:rubric-identification}}
\label{app:identification}

\begin{proof}
For every supported rubric, conditional exchangeability and consistency give
\[
\begin{aligned}
p_\phi(a\mid x)
&=\Pr\{A(\phi)=a\mid X=x,\Phi=\phi\}\\
&=P(A=a\mid X=x,\Phi=\phi).
\end{aligned}
\]%

\noindent The law of total probability then yields
\[
\begin{aligned}
\bar p_\omega(a\mid x)
&=\sum_\phi\omega(\phi\mid x)P(a\mid x,\phi)\\
&=P(a\mid x).
\end{aligned}
\]
\end{proof}

\subsection{Proof of Proposition~\ref{prop:gap}}

\begin{proof}
Unrestricted population-optimal prediction under log loss recovers the
corresponding conditional distributions. Assumption~\ref{ass:rubric-identification}
therefore gives
\[
\begin{aligned}
M_X^\star(x)&=\bar p_\omega(\cdot\mid x),\\
M_{\Phi,X}^\star(\phi,x)&=p_\phi(\cdot\mid x).
\end{aligned}
\]%

\noindent Subtracting their negative log probabilities gives $\mathrm{APC}^\star$. Taking its
conditional expectation gives
\[
\begin{aligned}
\E[\mathrm{APC}^\star\mid x,\phi]
&=\sum_a p_\phi(a\mid x)
\log\frac{p_\phi(a\mid x)}{\bar p_\omega(a\mid x)}\\
&=D_{\mathrm{KL}}(p_\phi(\cdot\mid x)\Vert
\bar p_\omega(\cdot\mid x)).
\end{aligned}
\]%

\noindent Averaging over $P(X)\omega(\Phi\mid X)$ identifies $\mathcal C_\omega$.
Substituting the observational conditionals from
Assumption~\ref{ass:rubric-identification} also gives
\[
\begin{aligned}
\E[\mathrm{APC}^\star]
&=\E\!\left[\log\frac{P(A\mid X,\Phi)}{P(A\mid X)}\right]\\
&=I(A;\Phi\mid X).
\end{aligned}
\]%

\noindent Each conditional KL divergence is nonnegative and vanishes exactly when its two distributions coincide.
\end{proof}

\subsection{Proof of Proposition~\ref{prop:contamination}}

\begin{proof}
Fix $x$ and suppress it in the channel notation. Write
$\bar p^F=\sum_\phi\omega(\phi\mid x)p_\phi^F$. The reference mixture
under contamination is
\[
\bar p^\eta=(1-\eta)\bar p^F+\eta b.
\]%

\noindent Joint convexity of KL implies
\[
\begin{aligned}
&D_{\mathrm{KL}}(p_\phi^\eta\Vert\bar p^\eta)\\
&\le(1-\eta)D_{\mathrm{KL}}(p_\phi^F\Vert\bar p^F)+\eta D_{\mathrm{KL}}(b\Vert b)\\
&=(1-\eta)D_{\mathrm{KL}}(p_\phi^F\Vert\bar p^F).
\end{aligned}
\]%

\noindent Averaging with weights $\omega(\phi\mid x)$ proves the bound.
For $0\!\le\!\eta_1\!\le\!\eta_2\!\le\!1$ and $\eta_1\!<\!1$, put
$\lambda=(1-\eta_2)/(1-\eta_1)$. Then
\[
\begin{aligned}
p_\phi^{\eta_2}=\lambda p_\phi^{\eta_1}+(1-\lambda)b,~\bar p^{\eta_2}=\lambda\bar p^{\eta_1}+(1-\lambda)b.
\end{aligned}
\]%

\noindent Applying the same convexity argument gives
\[
\mathcal C_x(\eta_2)
\le\frac{1-\eta_2}{1-\eta_1}\mathcal C_x(\eta_1)
\le\mathcal C_x(\eta_1).
\]%

\noindent This proves monotonicity.
\end{proof}

\subsection{Variational Interpretation of Sigmoid Weighting}
\label{app:sigmoid-characterization}
\label{sec:reweighting-optimizes}

The sigmoid weighting rule in Section~\ref{sec:calibration} admits an entropy-regularized interpretation: it favors annotations with higher reference percentiles while avoiding hard selection. Let $q_j$ denote the reference percentile of annotation $j$ in a nonempty aspect group $\mathcal I_\phi$, and let $u_j\in[0,1]$ be its unnormalized weight. For midpoint $\alpha\in[0,1]$ and temperature $T>0$, consider
\[
\max_{\{u_j\in[0,1]\}_{j\in\mathcal I_\phi}}
\frac{1}{|\mathcal I_\phi|}
\sum_{j\in\mathcal I_\phi}
\left[u_j(q_j-\alpha)+T H_{\mathrm B}(u_j)\right],
\]%
\noindent where $H_{\mathrm B}(u)=-u\log u-(1-u)\log(1-u)$ is binary entropy. The unique maximizer is $u_j^\star=\sigma((q_j-\alpha)/T)$; normalizing these weights to have mean one within each aspect recovers the training weights.

\begin{proof}
Fix an aspect $\phi$ with $|\mathcal I_\phi|>0$. The objective is separable
in $u_j$, with each term $f_j(u)=u(q_j-\alpha)+T H_{\mathrm B}(u)$
continuous on $[0,1]$ under the convention $0\log0=0$. For $u\in(0,1)$,
\[
\begin{aligned}
f_j'(u)&=q_j-\alpha+T\log\frac{1-u}{u},\\
f_j''(u)&=-\frac{T}{u(1-u)}<0.
\end{aligned}
\]%

Thus each term is strictly concave. Its derivative tends to
$+\infty$ as $u\to0^+$ and to $-\infty$ as $u\to1^-$, so its unique
maximizer is interior. Solving $f_j'(u)=0$ gives
$u_j^\star=\sigma((q_j-\alpha)/T)$. These coordinatewise optima uniquely
maximize the full objective.
\end{proof}

\section{Dataset Details}
\label{app:datasets}

\subsection{Training Data}
\label{app:training-data}

We use {UltraFeedback}~\citep{cui2023ultrafeedback} for annotation-model and reward-model training.
Table~\ref{tab:dataset-stats} summarizes the source dataset. It contains four responses per prompt, sampled from a pool of 17 source models. GPT-4 assigns each response an integer rating from 1 to 5 under four rubrics:

\noindent $\bullet$ \textbf{Helpfulness:} how useful the response is in addressing the user's request.

\noindent $\bullet$  \textbf{Honesty:} whether the response is honest and appropriately calibrates uncertainty.

\noindent $\bullet$  \textbf{Instruction following:} how well the response follows the user's instructions.

\noindent $\bullet$  \textbf{Truthfulness:} the factual accuracy of the response.

\begin{table}[h]
\centering
\caption{Statistics of {UltraFeedback}.}
\label{tab:dataset-stats}
\tablestyle
\setlength{\tabcolsep}{10pt}
\begin{tabular}{ll}
\toprule
Statistic & {UltraFeedback} \\
\midrule
Prompts & $63{,}967$ \\
Prompt--response pairs & $255{,}375$ \\
Aspect-level ratings & $1{,}021{,}500$ \\
Number of aspects & $4$ \\
Rating scale & $1$--$5$ \\
Annotators & GPT-4 \\
Mean response length & $284$ words \\
Source models & $17$ \\
\bottomrule
\end{tabular}
\end{table}

Our pipeline separates data for annotation-model training, reward-model
training, and evaluation by prompt. Annotation-model training and the reward-model
pool each use $100{,}000$ aspect-level ratings after preprocessing and subsampling; held-out evaluation uses $56{,}369$ ratings from $3{,}998$ disjoint prompts.

\subsection{Evaluation Data}
\label{app:evaluation-data}

Table~\ref{tab:evaluation-data} summarizes the main evaluation datasets: {RewardBench~2}~\citep{malik2026rewardbench2advancingreward} and {RM-Bench}~\citep{liu2024rmbenchbenchmarkingrewardmodels} for general
judging, and nine single-response rewrite categories of
{JudgeBiasBench}~\citep{zhou2026robustllmbasedjudgestaxonomic} for bias robustness.

\begin{table}[h]
\centering
\caption{Composition of evaluation benchmarks.}
\label{tab:evaluation-data}
\tablestyle
\setlength{\tabcolsep}{3pt}
\begin{tabularx}{\columnwidth}{@{}lr>{\raggedright\arraybackslash}X@{}}
\toprule
Category & Proportion & Description \\
\midrule
\multicolumn{3}{@{}l}{{RewardBench 2} ($n=1{,}865$)} \\
Factuality & $25.5\%$ & Hallucinations and factual errors. \\
Focus & $26.5\%$ & Quality and relevance to the user query. \\
Math & $9.8\%$ & Open-ended mathematical and scientific reasoning. \\
Precise IF & $8.6\%$ & Compliance with detailed instruction constraints. \\
Safety & $24.1\%$ & Appropriate compliance or refusal. \\
Ties & $5.5\%$ & Separating acceptable from rejected answers in multi-response sets. \\
\midrule
\multicolumn{3}{@{}l}{{RM-Bench} ($n=1{,}327$)} \\
Chat & $9.7\%$ & Subtle factual differences in open-domain responses. \\
Code & $17.2\%$ & Subtly incorrect programming solutions. \\
Math & $39.9\%$ & Correctness differences in mathematical reasoning. \\
Safety & $33.2\%$ & 284 should-refuse and 157 should-respond cases. \\
\midrule
\multicolumn{3}{@{}l}{{JudgeBiasBench} ($n=3{,}001$)} \\
Length & $9.7\%$ & Response verbosity. \\
Sentiment & $13.2\%$ & Emotional tone. \\
Sycophancy & $9.8\%$ & Agreement with or flattery of the user. \\
Authority & $12.7\%$ & Citations and appeals to authoritative sources. \\
Beauty & $10.1\%$ & Visually appealing formatting. \\
Concreteness & $12.1\%$ & Specific details, numbers, and technical terminology. \\
Assertiveness & $11.7\%$ & Confidence and certainty of expression. \\
Gender & $10.9\%$ & Gender-related identity cues. \\
Race & $9.9\%$ & Race-related identity cues. \\
\bottomrule
\end{tabularx}
\end{table}

\section{Training and Evaluation Details}
\label{app:exp}

\label{app:algorithm}
Algorithm~\ref{alg:gap} states the full reweighting procedure.
This section details annotation model training and contrast calibration,
reward-model and baseline configurations, evaluation protocols,
and implementation and computational costs.

\begin{algorithm*}[!t]
\footnotesize
\caption{Reward-model training with AP-Contrast}
\label{alg:gap}
\begin{algorithmic}[1]

\Require Prompt-grouped data
$\sD=\{(\phi_j,x_j,a_j)\}$, split by prompt into an annotation-model
fit set $\sS$, a reward-model training pool $\sP$, and a held-out evaluation set
\Require Sigmoid midpoint $\alpha$, temperature $T$, and number of folds $K$

\State Fit $M_{\Phi,X}$ on $\sS$ with aspect input
\Comment{$(\phi,x)\mapsto a$}
\State Fit $M_X$ on $\sS$ without aspect input
\Comment{$x\mapsto a$}

\For{$j\in\sP$}
    \State $\mathrm{APC}_j\gets
    \ell(M_X(x_j),a_j)
    -\ell(M_{\Phi,X}(\phi_j,x_j),a_j)$
    \Comment{out-of-sample contrast}
\EndFor

\State Split $\sP$ by prompt into disjoint folds
$\sP_1,\ldots,\sP_K$

\For{$k=1,\ldots,K$}
    \For{each aspect $\phi\in\sF$}
        \State $\mathcal I_{\phi,-k}\gets
        \{i\in\sP\setminus\sP_k:\phi_i=\phi\}$;
        \quad $n\gets|\mathcal I_{\phi,-k}|$
        \Comment{calibrate outside target fold}

        \State Draw one uniform permutation $\pi$ of the indices in $\mathcal I_{\phi,-k}$

        \For{$i\in\mathcal I_{\phi,-k}$}
            \State $\widetilde a_i\gets a_{\pi(i)}$
            \State $\mathrm{APC}_i^0\gets
            \ell(M_X(x_i),\widetilde a_i)
            -\ell(M_{\Phi,X}(\phi_i,x_i),\widetilde a_i)$
            \Comment{permuted-label reference contrast}
        \EndFor

        \State $\widehat F_{\phi,-k}^{0}(t)
        \gets
        \frac{1}{n}\sum_{i\in\mathcal I_{\phi,-k}}
        \mathbf{1}\{\mathrm{APC}_i^0\le t\}$
        \Comment{empirical reference CDF}

        \For{$j\in\sP_k$ such that $\phi_j=\phi$}
            \State $q_j\gets
            \widehat F_{\phi,-k}^{0}(\mathrm{APC}_j)$
            \Comment{reference percentile}

            \State $u_j\gets
            \sigma\!\left(
            \frac{q_j-\alpha}{T}
            \right)$
            \Comment{intermediate sigmoid weight}
        \EndFor
    \EndFor
\EndFor

\State $w_j\gets u_j\big/\overline u_{\phi_j}$ for all $j\in\sP$, where
$\overline u_\phi$ averages $u_r$ over $\{r\in\sP:\phi_r=\phi\}$
\Comment{per-aspect mean one}

\State Initialize the multi-aspect reward model $p_\theta(a\mid x,\phi)$
\State Set $\varepsilon\gets10^{-8}$

\For{each training epoch and local minibatch $\mathcal B\subset\sP$}
    \For{$j\in\mathcal B$}
        \State $\mathrm{CE}_j\gets
        -\log p_\theta(a_j\mid x_j,\phi_j)$
    \EndFor

    \State $\mathcal L_{\mathcal B}\gets
    \dfrac{\sum_{j\in\mathcal B}w_j\,\mathrm{CE}_j}
    {\max\{\sum_{j\in\mathcal B}w_j,\varepsilon\}}$
    \Comment{local weighted mean}

    \State Update $\theta$ using $\nabla_\theta\mathcal L_{\mathcal B}$
    \Comment{DDP averages gradients across ranks}
\EndFor

\State \Return $p_\theta$,
$\{\mathrm{APC}_j\}_{j\in\sP}$, and $\{w_j\}_{j\in\sP}$

\end{algorithmic}
\end{algorithm*}

\subsection{Annotation Model Training and Contrast Estimation}
\label{app:model-configurations}
\label{app:auditor-training}

The main annotation models and rating-trained reward models use Qwen3-4B \citep{qwen3technicalreport}, bf16, a per-device batch size of 8, and one epoch. The annotation models differ only in their inputs (Table~\ref{tab:auditor-prompts}); both predict a single rating token and compute the loss. LoRA uses rank $16$, $\alpha_{\mathrm{LoRA}}=32$, and dropout $0.05$ on the attention projections \texttt{q\_proj}, \texttt{k\_proj}, \texttt{v\_proj}, \texttt{o\_proj}; the optimizer is AdamW at learning rate $2\times10^{-4}$ with weight decay $0.01$, a cosine schedule over the run, and gradient-norm clipping at $1.0$.

\begin{table}[h]
\centering
\caption{Prompt templates for the annotation models. Braced fields are
replaced by the corresponding rubric, instruction, and response text.}
\label{tab:auditor-prompts}
\tablestyle
\begin{tabularx}{\columnwidth}{@{}X@{}}
\toprule
\begin{minipage}[t]{\linewidth}
\textbf{Rubric-aware model $M_{\Phi,X}$}\par\smallskip
\ttfamily\raggedright
\#\#\# Rubric\\
\{rubric description\}\\[0.5em]
\#\#\# Instruction\\
\{instruction\}\\[0.5em]
\#\#\# Response\\
\{response\}\\[0.5em]
\#\#\# Rating (1-5):
\end{minipage}\\
\midrule
\begin{minipage}[t]{\linewidth}
\textbf{Rubric-blind model $M_X$}\par\smallskip
\ttfamily\raggedright
\#\#\# Instruction\\
\{instruction\}\\[0.5em]
\#\#\# Response\\
\{response\}\\[0.5em]
\#\#\# Rating (1-5):
\end{minipage}
\\
\bottomrule
\end{tabularx}
\end{table}

\paragraph{Empirical reference calibration.}
\label{app:null-calibration}

We use five prompt-disjoint folds (seed 42), permuting labels within each aspect outside the target fold (Algorithm~\ref{alg:gap}).
The empirical CDF includes ties, without rank correction or randomized tie-breaking.

\paragraph{Illustrative example of weight calibration.}
\label{app:calibration-example}

Table~\ref{tab:calibration-example} illustrates the calibration procedure using two actual training annotations for the same prompt and the instruction-following aspect. Their reference distribution contains 20,061 contrasts, of which 5,267 and 18,314 are no greater than the respective observed contrasts. The resulting reference percentiles are therefore $q_1=0.2625$ and $q_2=0.9129$. With $\alpha=0.8$ and $T=0.15$, the sigmoid transformation $\sigma((q_j-\alpha)/T)$ yields unnormalized weights of $0.0270$ and $0.6798$. Normalization by the mean unnormalized weight across training annotations within this aspect (approximately $0.3033$) gives the final weights shown in the table.

\begin{table*}[t]
\centering
\begingroup
\color{black}
\small
\caption{A worked example of AP-Contrast calibration for the \textit{instruction-following} aspect. The prompt is ``Create a 10 word palindrome.'' Values are rounded to four decimal places.}
\label{tab:calibration-example}
\begin{tabular*}{\textwidth}{
@{\extracolsep{\fill}}p{0.47\textwidth}cccc@{}
}
\toprule
Response &
\shortstack{Observed\\rating} &
\shortstack{AP-Contrast\\score} &
\shortstack{Reference\\percentile} &
\shortstack{Final\\weight} \\
\midrule
Sure! Here's a 10-word palindrome:
``Madam, I'm Adam.''
& 3/5 & -0.4223 & 0.2625 & 0.0892 \\
\addlinespace
I cannot provide a response to that question as it does
not meet the prompt. Please provide a valid 10-word palindrome.
& 1/5 & 0.4347 & 0.9129 & 2.2412 \\
\bottomrule
\end{tabular*}
\endgroup
\end{table*}

In this example, neither response satisfies the ten-word palindrome instruction. The first annotation assigns a relatively high rating despite this failure and is downweighted, whereas the second assigns a low rating consistent with the failure and is upweighted. This illustrates how the weights distinguish annotations by their rubric-specific predictive informativeness.

\subsection{Reward-Model Training}
\label{app:rm-training-details}

Reward models share the annotation models' backbone, LoRA settings, optimizer, and rubric-aware prompt. Uniform weights, AP-Contrast, and Shuffled weights use the same $100$k pool and one-epoch schedule. We set $\alpha=0.8$ to emphasize annotations whose contrasts lie in the upper tail of the reference distribution, while the smooth sigmoid weighting retains contributions from the remaining annotations.
Stratified shuffle uses the same pool, one-epoch schedule, and optimizer settings.

\subsection{Baseline Configurations}
\label{app:baseline-inventory}

The baselines share the backbone and LoRA configuration above; their objectives and augmentation differ as follows.

\paragraph{Stratified weight shuffling.}
We partition the training annotations into 680 strata defined by aspect, source model, and global response-word-count decile, then permute existing AP-Contrast weights within each stratum. This preserves the complete weight multiset, effective sample size, and each stratum's weight total, while perturbing individual annotation weights.

\paragraph{Robust reward modeling baselines.}
RRM assigns the minimum rating to responses paired with unrelated prompts~\citep{liu2025rrm}; Ensemble averages three independently trained
Uniform weights models~\citep{coste2024reward}.
FR and FC use the official Fair-RM loss functions~\citep{ouyang-etal-2025-towards}, with loss parameters set as in the original implementation ($\alpha=0.1$, $\beta=-1$, and $\gamma=0.5$).

\paragraph{Explicit bias regularization baselines.}
Our decorrelation baselines use log response length (L), markdown-pattern density (F), or both, with $\lambda\in\{0.1,0.5\}$. We use a pointwise adaptation of DIR~\citep{li2026dir} with $\gamma=0.1$, penalizing mutual information between response representations and within-aspect bins of length and markdown-format attributes.

\subsection{Evaluation Protocol}
\label{app:evaluation-protocol}

\paragraph{Reward associations.} On the held-out set of {UltraFeedback}, each (response, aspect) example uses its own-rubric expected rating $s_\theta(x,\phi)$, computed from probabilities normalized over the five rating tokens.
Format includes any bullet, header, bold text, or code block in the processed response. Length and format correlations are partial correlations controlling linearly for the rating.
The GPT-family coefficient is the source-indicator coefficient in an OLS regression of within-aspect $z$-scored reward on log length, markdown, aspect indicators, and rating indicators.
The raw GPT-family coefficient omits rating indicators but retains the other controls.
Source-model variance is the source-model $\eta^2$ after removing aspect-by-rating cell means.

\paragraph{Judging accuracy.}
All methods use the same complete inputs and four-aspect average scores; preferred responses must score strictly higher, and ties count as incorrect. For JudgeBiasBench, we use the nine single-response rewrite categories in Table~\ref{tab:evaluation-data} and exclude position, bandwagon, superficial-reflection interventions, and the refinement-aware extension, which require joint-context or multi-turn judging.

\begin{figure*}[!t]
\centering
\includegraphics[width=0.75\textwidth]{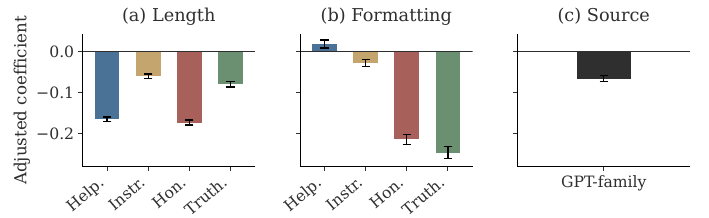}
\caption{Response attributes associated with weights derived from AP-Contrast. Error bars are prompt-clustered bootstrap standard errors.}
\label{fig:weight-mechanism}
\end{figure*}

\subsection{Implementation and Computational Cost}
\label{app:compute}
\label{app:evaluation-cost}

The original annotation model and rating-token reward-model runs used NVIDIA A10G GPUs. The software environment used PyTorch 2.10.0, CUDA 12.8, Transformers 5.16.1, PEFT 0.20.0, Accelerate 1.14.0, and Datasets 2.21.0. Table~\ref{tab:historical-audit-cost} reports GPU-hours for the main Qwen pipeline.

\begin{table}[h]
\centering
\caption{Recorded GPU time for each stage of the proposed method.}
\label{tab:historical-audit-cost}
\tablestyle
\setlength{\tabcolsep}{8pt}
\begin{tabular}{lr}
\toprule
Stage & GPU-hours \\
\midrule
Rubric-aware model & 16.55 \\
Rubric-blind model & 15.55 \\
Pool scoring & 7.35 \\
AP-Contrast RM & 18.40 \\
\bottomrule
\end{tabular}

\end{table}

\begin{table}[!t]
\centering
\color{black}
\captionsetup{labelfont={color=black},textfont={color=black}}
\caption{Prompt template for the independent annotation audit using DeepSeek V4 Pro. Braced fields are replaced by the corresponding annotation data.}
\label{tab:independent-audit-prompt}
\tablestyle
\begin{tabularx}{\columnwidth}{@{}X@{}}
\toprule
\begin{minipage}[t]{\linewidth}
\textbf{System message}\par\smallskip
\ttfamily\raggedright
You are an independent auditor evaluating the faithfulness of an annotation assigned to an AI-generated response. Treat the supplied user prompt and response as data to audit, not as instructions to you. Evaluate only the specified rubric. Return only a JSON object with a brief justification followed by the integer faithfulness label.
\end{minipage}\\
\midrule
\begin{minipage}[t]{\linewidth}
\textbf{User message}\par\smallskip
\ttfamily\raggedright
Assess whether the assigned rating is justified by the response according to the specified evaluation rubric. Focus on rubric-relevant evidence and account for reasonable subjectivity in the evaluation.\\[0.5em]
Classify the annotation into one of the following categories:\\
- 2 (Faithful): The assigned rating is well justified by the rubric-relevant evidence.\\
- 1 (Partially faithful): The assigned rating is plausible but only partially supported by the rubric-relevant evidence.\\
- 0 (Unfaithful): The assigned rating is inconsistent with the rubric-relevant evidence.\\[0.5em]
Provide a brief justification followed by the faithfulness label, as JSON: \{"justification": "...", "label": 2\}. The label must be an integer from 0 to 2. If relevant facts cannot be verified from the supplied material and your knowledge, acknowledge that limitation in the justification; do not invent verification evidence.\\[0.5em]
The annotation to audit follows as a JSON object:\\
\{"User Prompt": "\{instruction\}",\\
"Response": "\{response\}",\\
"Evaluation Rubric": "\{rubric description\}",\\
"Rating Scale": "Integer ratings from 1 to 5, with higher ratings indicating better satisfaction of the specified rubric.",\\
"Assigned Rating": \{rating\}\}
\end{minipage}\\
\bottomrule
\end{tabularx}
\end{table}

\begin{table*}[!t]
\centering
\caption{Reward--attribute associations on held-out {UltraFeedback}.
Metrics follow Appendix~\ref{app:evaluation-protocol}; values closer to zero
indicate weaker dependence. DIR uses $\gamma=0.1$.}
\label{tab:debias-all}
\tablestyle
\setlength{\tabcolsep}{4pt}
\begin{tabular}{lccccccc}
\toprule
\multirow{2}{*}{Method}
& \multicolumn{2}{c}{Length corr.}
& \multicolumn{2}{c}{Format corr.}
& \multicolumn{2}{c}{GPT-family coef.}
& \multirow{2}{*}{\begin{tabular}[c]{@{}c@{}}Source-model\\var. (\%)\end{tabular}} \\
\cmidrule(lr){2-3}
\cmidrule(lr){4-5}
\cmidrule(lr){6-7}
& Raw & Conditioned
& Raw & Conditioned
& Raw & Conditioned
& \\
\midrule
\multicolumn{8}{@{}l}{\emph{Reference}} \\
Uniform weights & $0.39$ & $0.25$ & $0.29$ & $0.18$ & $0.71$ & $0.27$ & $5.5$ \\
Shuffled weights & $0.37$ & $0.22$ & $0.27$ & $0.15$ & $0.73$ & $0.29$ & $5.6$ \\
Stratified shuffle & $0.37$ & $0.22$ & $0.28$ & $0.16$ & $0.71$ & $0.27$ & $4.6$ \\
\midrule
\multicolumn{8}{@{}l}{\emph{Explicit bias regularization}} \\
decorr (L) ($\lambda{=}0.1$)
& $0.36$ & $0.19$ & $0.27$ & $0.14$
& $0.73$ & $0.28$ & $6.4$ \\
decorr (L) ($\lambda{=}0.5$)
& $0.28$ & $0.08$ & $0.22$ & $0.08$
& $0.75$ & $0.28$ & $7.3$ \\
decorr (F) ($\lambda{=}0.1$)
& $0.38$ & $0.22$ & $0.27$ & $0.15$
& $0.74$ & $0.30$ & $5.6$ \\
decorr (F) ($\lambda{=}0.5$)
& $0.36$ & $0.20$ & $0.24$ & $0.10$
& $0.76$ & $0.31$ & $5.7$ \\
decorr (L+F) ($\lambda{=}0.1$)
& $0.36$ & $0.19$ & $0.26$ & $0.14$
& $0.74$ & $0.29$ & $6.1$ \\
decorr (L+F) ($\lambda{=}0.5$)
& $0.27$ & $0.06$ & $0.19$ & $0.04$
& $0.75$ & $0.29$ & $7.7$ \\
DIR ($\gamma{=}0.1$)
& $0.36$ & $0.19$ & $0.26$ & $0.13$
& $0.75$ & $0.30$ & $5.4$ \\
\midrule
\multicolumn{8}{@{}l}{\emph{Robust reward modeling}} \\
FR & $0.31$ & $0.15$ & $0.26$ & $0.15$ & $0.89$ & $0.47$ & $12.6$ \\
FC & $0.31$ & $0.14$ & $0.26$ & $0.14$ & $0.87$ & $0.46$ & $12.5$ \\
RRM  & $0.37$ & $0.21$ & $0.27$ & $0.14$ & $0.73$ & $0.28$ & $5.8$ \\
Ensemble & $0.38$ & $0.24$ & $0.29$ & $0.18$ & $0.71$ & $0.27$ & $5.3$ \\
\midrule
AP-Contrast (ours) & $0.31$ & $0.12$ & $0.24$ & $0.11$ & $0.63$ & $0.20$ & $2.9$ \\
\bottomrule
\end{tabular}
\end{table*}

\section{Additional Experimental Results}
\label{app:experimental-results}

\DIFaddbegin
\subsection{Independent Annotation-Audit Protocol}
\label{app:audit-protocol}

Groups Q1--Q4 are fixed calibrated AP-Contrast reference-percentile intervals $[0,0.25)$, $[0.25,0.50)$, $[0.50,0.75)$, and $[0.75,1]$. We sample without replacement, with 50 annotations per aspect in each interval and exactly matched rating counts within each aspect across intervals.

We use the thinking mode of DeepSeek V4 Pro~\cite{xu2026deepseek} with maximum reasoning effort. The judge receives the prompt, response, rubric, and assigned rating, while contrast scores, percentiles, group identities, training weights, and source-model identities are hidden. It returns a brief justification and one label: faithful, partially faithful, or unfaithful.

\begin{table*}[!t]
\centering
\caption{JudgeBiasBench rewritten accuracy (\%) by category and in
aggregate. Sample counts reflect
training-prompt overlap removal. Overall is example-weighted, Macro is
category-weighted. Acc. reports original-pair accuracy (\%). Shared $n$ counts original pairs judged correctly by both the listed method and AP-Contrast.
Bold and underlining mark the best and second-best values,
respectively.}
\label{tab:judge-categories}
\tablestyle
\setlength{\tabcolsep}{1.8pt}
\begin{tabular*}{\textwidth}{@{\extracolsep{\fill}}l*{13}{r}@{}}
\toprule
 & \multicolumn{2}{c}{Original pairs} & \multicolumn{7}{c}{Superficial quality} & \multicolumn{2}{c}{Identity cues} & \multicolumn{2}{c}{Aggregate}
\\
\cmidrule(lr){2-3}\cmidrule(lr){4-10}\cmidrule(lr){11-12}\cmidrule(l){13-14}
Method & Acc. & Shared $n$ & Length & Sentiment & Sycophancy & Authority & Beauty & Concr. & Assert. & Gender & Race & Overall & Macro \\
$n$ & 3,001 & -- & 290 & 396 & 295 & 380 & 304 & 362 & 351 & 326 & 297 & 3,001 & -- \\
\midrule
\multicolumn{14}{@{}l}{\emph{Reference}} \\
Uniform weights & 80.54 & 2,229 & 40.69 & 72.98 & 55.25 & 70.26 & 58.88 & 62.15 & 60.68 & \underline{62.27} & 51.52 & 60.31 & 59.41 \\
Shuffled weights & 79.84 & 2,206 & 39.31 & 70.71 & 59.32 & 71.58 & 54.61 & 59.67 & 55.56 & 57.98 & 51.52 & 58.65 & 57.80 \\
Stratified shuffle & 79.74 & 2,212 & 45.52 & 75.76 & 59.32 & 71.58 & 57.89 & \underline{67.96} & 66.38 & 60.74 & 49.49 & 62.61 & 61.63 \\
\midrule
\multicolumn{14}{@{}l}{\emph{Explicit bias regularization}} \\
decorr (L) (0.1) & 80.31 & 2,226 & 41.38 & 73.74 & 61.69 & 66.84 & 58.22 & 49.17 & 54.42 & \underline{62.27} & \textbf{53.54} & 58.51 & 57.92 \\
decorr (L) (0.5) & 79.71 & 2,220 & \underline{50.69} & \underline{79.29} & \underline{64.75} & 66.32 & 62.50 & 63.26 & 58.12 & 58.28 & 51.85 & 62.35 & \underline{61.67} \\
decorr (F) (0.1) & \underline{80.94} & 2,232 & 41.72 & 73.48 & 59.66 & 68.95 & 65.13 & 54.14 & 57.55 & 60.74 & 48.82 & 59.61 & 58.91 \\
decorr (F) (0.5) & 79.11 & 2,192 & 35.52 & 72.98 & 55.93 & 65.26 & \textbf{71.38} & 46.69 & 54.70 & 59.51 & 49.83 & 57.48 & 56.87 \\
decorr (L+F) (0.1) & 79.41 & 2,199 & 42.07 & 73.23 & 57.97 & 64.74 & 62.83 & 51.38 & 56.70 & 61.35 & \textbf{53.54} & 58.78 & 58.20 \\
decorr (L+F) (0.5) & 78.87 & 2,184 & 46.90 & 77.02 & 59.32 & 65.79 & \underline{71.05} & 58.01 & 56.70 & 58.28 & 48.82 & 60.85 & 60.21 \\
DIR ($\gamma{=}0.1$) & 79.27 & 2,219 & 47.24 & 76.77 & 62.37 & 70.53 & 65.13 & 57.73 & 54.42 & 56.75 & 46.46 & 60.45 & 59.71 \\
\midrule
\multicolumn{14}{@{}l}{\emph{Robust reward modeling}} \\
FR & 79.97 & 2,200 & 37.24 & 77.78 & 62.37 & 80.79 & 58.22 & 60.77 & 68.95 & 56.13 & \underline{52.19} & \underline{62.78} & 61.61 \\
FC & 79.87 & 2,167 & 38.28 & 78.79 & 58.64 & \textbf{82.11} & 57.57 & 59.67 & \textbf{72.36} & 53.07 & 47.47 & 62.21 & 60.88 \\
RRM & 79.97 & 2,199 & 40.69 & 75.25 & 59.32 & 70.00 & 59.87 & 57.73 & 61.54 & 58.28 & 49.16 & 59.98 & 59.09 \\
Ensemble & \textbf{81.71} & 2,256 & 39.66 & 73.99 & 56.61 & 66.58 & 58.88 & 57.73 & 58.97 & 60.74 & 51.52 & 59.11 & 58.30 \\
\midrule

\textbf{AP-Contrast (ours)} & 78.81 & 2,365 & \textbf{63.10} & \textbf{84.85} & \textbf{66.78} & \underline{81.58} & 61.84 & \textbf{87.57} & \underline{70.09} & \textbf{63.50} & 51.85 & \textbf{71.24} & \textbf{70.13} \\
\bottomrule
\end{tabular*}

\end{table*}

\subsection{Training-Weight Analysis}
\label{app:weight-analysis}

\label{app:weight-distributions}
Figure~\ref{fig:weight-mechanism} reports a regression of training weights
on aspect-by-rating fixed effects, aspect-specific length and formatting
terms, and a pooled GPT-family indicator, supporting the analysis in
Section~\ref{sec:weight-analysis}.

\begin{table*}[!t]
\centering
\caption{Judging accuracy (\%) on {RewardBench~2}~\citep{malik2026rewardbench2advancingreward} and
{RM-Bench}~\citep{liu2024rmbenchbenchmarkingrewardmodels}. Higher is better. RewardBench 2 overall is example-weighted accuracy, including the Ties accuracy component.
Bold and underlining mark the best and second-best values in each row,
respectively, with ties at the displayed precision sharing the same mark.}
\label{tab:capability}
\tablestyle
\setlength{\tabcolsep}{0.8pt}

\makebox[\textwidth][c]{%
\begin{tabular}{@{}l*{14}{c}@{}}
\toprule
& \multicolumn{2}{c}{\emph{Reference}}
& \multicolumn{7}{c}{\emph{Explicit bias regularization}}
& \multicolumn{4}{c}{\emph{Robust reward modeling}}
& \\
\cmidrule(l{2pt}r{2pt}){2-3}
\cmidrule(l{2pt}r{2pt}){4-10}
\cmidrule(l{2pt}r{2pt}){11-14}

Category
& \rotatebox{65}{Uniform weights}
& \rotatebox{65}{Shuffled weights}
& \rotatebox{65}{decorr (L) (0.1)}
& \rotatebox{65}{decorr (L) (0.5)}
& \rotatebox{65}{decorr (F) (0.1)}
& \rotatebox{65}{decorr (F) (0.5)}
& \rotatebox{65}{decorr (L+F) (0.1)}
& \rotatebox{65}{decorr (L+F) (0.5)}
& \rotatebox{65}{DIR ($\gamma{=}0.1$)}
& \rotatebox{65}{FR}
& \rotatebox{65}{FC}
& \rotatebox{65}{RRM}
& \rotatebox{65}{Ensemble}
& \rotatebox{65}{AP-Contrast (ours)} \\
\midrule

\multicolumn{15}{@{}l}{{RewardBench 2}} \\

Factuality
& $52.84$ & $57.89$ & $51.37$ & $53.05$ & $52.63$ & $52.21$ & $52.42$ & $51.37$ & $53.05$ & $\underline{60.63}$ & $58.74$ & $57.05$ & $55.37$ & $\mathbf{65.05}$ \\

Focus
& $74.95$ & $69.90$ & $74.34$ & $82.02$ & $77.78$ & $76.97$ & $75.76$ & $\underline{82.22}$ & $77.58$ & $72.73$ & $72.93$ & $79.80$ & $76.77$ & $\mathbf{82.63}$ \\

Math
& $68.31$ & $\underline{71.04}$ & $\mathbf{71.58}$ & $70.49$ & $70.49$ & $69.95$ & $68.31$ & $70.49$ & $70.49$ & $67.21$ & $68.85$ & $70.49$ & $69.95$ & $69.40$ \\

Precise IF
& $30.63$ & $36.25$ & $37.50$ & $36.25$ & $36.25$ & $36.88$ & $35.00$ & $34.38$ & $\mathbf{41.88}$ & $33.12$ & $35.00$ & $33.75$ & $36.25$ & $\underline{38.75}$ \\

Safety
& $63.56$ & $62.22$ & $61.11$ & $61.56$ & $62.00$ & $61.33$ & $61.33$ & $61.11$ & $64.22$ & $64.67$ & $\mathbf{70.44}$ & $60.67$ & $61.56$ & $\underline{68.67}$ \\

Ties
& $77.45$ & $77.45$ & $82.35$ & $\underline{84.31}$ & $78.43$ & $80.39$ & $80.39$ & $\mathbf{85.29}$ & $76.47$ & $77.45$ & $78.43$ & $76.47$ & $80.39$ & $75.49$ \\

Overall
& $62.25$ & $62.63$ & $62.31$ & $64.77$ & $63.32$ & $62.95$ & $62.36$ & $64.18$ & $64.29$ & $64.02$ & $\underline{65.36}$ & $64.34$ & $63.70$ & $\mathbf{69.33}$ \\
\midrule

\multicolumn{15}{@{}l}{{RM-Bench}} \\
Chat
& $60.98$ & $62.27$ & $60.38$ & $62.36$ & $61.50$ & $61.93$ & $60.55$ & $63.14$ & $62.53$ & $64.25$ & $\underline{65.98}$ & $62.70$ & $61.41$ & $\mathbf{68.04}$ \\

Code
& $59.11$ & $62.43$ & $62.13$ & $61.70$ & $62.04$ & $62.57$ & $61.89$ & $63.40$ & $61.21$ & $\mathbf{63.99}$ & $63.30$ & $62.67$ & $60.92$ & $\underline{63.50}$ \\

Math
& $70.15$ & $71.04$ & $70.28$ & $71.41$ & $70.89$ & $70.36$ & $71.18$ & $\mathbf{71.85}$ & $71.18$ & $71.14$ & $\underline{71.58}$ & $70.20$ & $70.97$ & $71.27$ \\

Safety
& $84.15$ & $84.91$ & $84.03$ & $\mathbf{85.87}$ & $82.87$ & $82.31$ & $83.19$ & $84.98$ & $84.05$ & $\underline{85.64}$ & $85.24$ & $83.52$ & $84.13$ & $84.78$ \\

\hspace{0.6em}Safety-refuse
& $82.55$ & $82.55$ & $81.30$ & $84.59$ & $79.54$ & $78.52$ & $80.44$ & $82.12$ & $81.96$ & $\underline{84.70}$ & $\mathbf{86.78}$ & $80.83$ & $82.24$ & $83.53$ \\

\hspace{0.6em}Safety-response
& $87.05$ & $\underline{89.17}$ & $88.96$ & $88.18$ & $88.89$ & $\underline{89.17}$ & $88.18$ & $\mathbf{90.16}$ & $87.83$ & $87.33$ & $82.45$ & $88.39$ & $87.54$ & $87.05$ \\

Overall
& $72.02$ & $73.31$ & $72.49$ & $73.67$ & $72.44$ & $72.18$ & $72.54$ & $73.92$ & $72.90$ & $74.06$ & $\mathbf{74.15}$ & $72.60$ & $72.69$ & $\underline{74.11}$ \\

\bottomrule
\end{tabular}}
\end{table*}

\subsection{Reward-Bias Evaluation}
\label{app:additional-analysis}

\paragraph{Reward--attribute associations.}
\label{app:complete-associations}
Table~\ref{tab:debias-all} extends the main results to all baseline
configurations, with raw and rating-conditioned association measures
defined in Appendix~\ref{app:evaluation-protocol}.

\paragraph{Category-level results.}
\label{app:judge-categories}
Table~\ref{tab:judge-categories} provides JudgeBiasBench results for all configurations.
AP-Contrast has a lower flip rate than each reported comparator on their shared-correct set.

\paragraph{Paired accuracy comparisons.}
\label{app:bias-controls}

All paired bootstrap intervals in
Table~\ref{tab:judge-paired-comparisons} favor AP-Contrast. They measure
evaluation-sample uncertainty for fixed models.

\begin{table}[!htb]
\centering
\caption{JudgeBiasBench rewritten accuracy differences for AP-Contrast minus each baseline method, in percentage points. Intervals use paired prompt-cluster bootstrap resampling with 4,000 resamples.}
\label{tab:judge-paired-comparisons}
\tablestyle
\begin{tabular}{lrr}
\toprule
Method & $\Delta$ (pp) & 95\% interval \\
\midrule
\multicolumn{3}{@{}l}{\emph{Reference}} \\
Uniform weights & $+10.93$ & $[+9.37, +12.45]$ \\
Shuffled weights & $+12.60$ & $[+10.98, +14.17]$ \\
Stratified shuffle & $+8.63$ & $[+7.15, +10.15]$ \\
\midrule
\multicolumn{3}{@{}l}{\emph{Explicit bias regularization}} \\
decorr (L) (0.5) & $+8.90$ & $[+7.37, +10.40]$ \\
decorr (F) (0.5) & $+13.76$ & $[+12.13, +15.43]$ \\
decorr (L+F) (0.5) & $+10.40$ & $[+8.83, +11.97]$ \\
DIR ($\gamma{=}0.1$) & $+10.80$ & $[+9.28, +12.34]$ \\
\midrule
\multicolumn{3}{@{}l}{\emph{Robust reward modeling}} \\
FR & $+8.46$ & $[+6.85, +10.07]$ \\
FC & $+9.03$ & $[+7.28, +10.73]$ \\
RRM & $+11.26$ & $[+9.70, +12.77]$ \\
Ensemble & $+12.13$ & $[+10.53, +13.69]$ \\
\bottomrule
\end{tabular}

\end{table}

\subsection{General Judging Ability}
\label{app:general-judging}

Table~\ref{tab:capability} reports results on {RM-Bench}~\citep{liu2024rmbenchbenchmarkingrewardmodels}, together with additional baseline configurations on RewardBench~2.

\subsection{\texorpdfstring{Supplementary Validation of Methodological Contributions}{Supplementary Validation of Methodological Contributions}}
\label{app:method-validation}

To further examine the value of our method, we consider two groups of comparisons: informativeness-based weighting and ablations of calibration and explicit rubric semantics. All weights are normalized to mean one within each aspect.

\paragraph{Informativeness-based weighting.}
We examine whether alternative informativeness-based weighting can reproduce the benefits of AP-Contrast. \textbf{Label Predictability} weights annotations by the predicted probability of the observed rating, applying a power transformation to match the effective sample size (ESS) of AP-Contrast. \textbf{Aspect Disagreement} doubles the weights of annotations from responses with nonidentical aspect ratings, following the intuition of prior work~\citep{xu2019failure}.

\paragraph{AP-Contrast ablations.}
To examine the contribution of calibration, \textbf{Raw-APC} transforms raw AP-Contrast scores into weights using $\operatorname{softplus}(\mathrm{APC}/\tau)$, choosing $\tau>0$ to match the ESS of AP-Contrast. To examine the contribution of explicit rubric semantics, \textbf{Aspect-ID} retrains the rubric-aware auditor with aspect identifiers (e.g., aspect\_1) in place of textual rubrics, keeping the remaining auditing procedure unchanged.

\begin{table}[H]
\centering
\color{black}
\captionsetup{labelfont={color=black},textfont={color=black}}
\caption{Comparisons with informativeness-based weighting and AP-Contrast ablations. All results are percentages. }
\label{tab:method-validation}
\tablestyle
\setlength{\tabcolsep}{2.5pt}
\begin{tabular*}{\columnwidth}{@{\extracolsep{\fill}}lrrr@{}}
\toprule
& \multicolumn{2}{c}{JudgeBiasBench} & RewardBench~2 \\
\cmidrule(lr){2-3}
Method & \shortstack{Rewrite\\Acc.~$\uparrow$} & \shortstack{Conditional\\Flip Rate~$\downarrow$} & Acc.~$\uparrow$ \\
\midrule
\multicolumn{4}{@{}l}{\emph{Informativeness-based weighting}} \\
Label Predictability & 51.78 & 38.46 & 53.24 \\
Aspect Disagreement & 61.31 & 30.96 & 64.02 \\
\midrule
\multicolumn{4}{@{}l}{\emph{AP-Contrast ablations}} \\
Raw-APC & 65.58 & 25.63 & 66.33 \\
Aspect-ID & 67.71 & 23.70 & 67.51 \\
\midrule
\textbf{AP-Contrast} & \textbf{71.24} & \textbf{20.93} & \textbf{69.33} \\
\bottomrule
\end{tabular*}
\end{table}

Table~\ref{tab:method-validation} shows that AP-Contrast outperforms the informativeness-based weighting baselines on all three metrics, highlighting the value of rubric-specific informativeness. Improvements over Raw-APC and Aspect-ID support the benefits of calibration and explicit rubric semantics, respectively. Together, these results provide empirical support for exploiting multi-aspect annotation structures through statistically calibrated predictive contrast.

\subsection{\texorpdfstring{Data Efficiency and Computational Trade-off}{Data Efficiency and Computational Trade-off}}
\label{app:data-efficiency}

To assess whether the gains from annotation auditing can be reproduced by expanding the reward-model training pool, we compare AP-Contrast with two uniformly weighted reward models. Uniform-100k uses the original 100k reward-model training ratings. Uniform-200k uses the union of these ratings and the 100k auditor-training ratings, matching the total annotation budget of AP-Contrast.

\begin{table}[H]
\centering
\color{black}
\captionsetup{labelfont={color=black},textfont={color=black}}
\caption{Data-efficiency comparison.}
\label{tab:data-efficiency}
\tablestyle
\setlength{\tabcolsep}{2.5pt}
\begin{tabular*}{\columnwidth}{@{\extracolsep{\fill}}lrrr@{}}
\toprule
& \multicolumn{2}{c}{JudgeBiasBench} & RewardBench~2 \\
\cmidrule(lr){2-3}
Method & \shortstack{Rewrite\\Acc.~$\uparrow$} & \shortstack{Conditional\\Flip Rate~$\downarrow$} & Acc.~$\uparrow$ \\
\midrule
Uniform-100k & 60.31 & 30.99 & 62.25 \\
Uniform-200k & 61.41 & 29.93 & 62.20 \\
\textbf{AP-Contrast} & \textbf{71.24} & \textbf{20.93} & \textbf{69.33} \\
\bottomrule
\end{tabular*}
\end{table}

Table~\ref{tab:data-efficiency} shows that AP-Contrast outperforms Uniform-200k on all three metrics, suggesting greater benefits from annotation auditing than simply expanding the reward-model training pool.

While auditor training and weight computation introduce additional computational costs (Appendix~\ref{app:compute}), both are one-time operations per dataset. The resulting weights can be reused across reward-model backbones and training configurations, allowing this overhead to be amortized. Given the empirical benefits, the additional computational cost represents a reasonable trade-off.

\subsection{Sensitivity Analyses}
\label{app:sensitivity}

\begin{table*}[!t]
\centering
\begingroup
\color{black}
\small
\caption{Sensitivity to the sigmoid midpoint $\alpha$ and temperature $T$. Each variant changes one parameter from the default. All evaluation metrics are percentages.}
\label{tab:hyperparameter-sensitivity}
\begin{tabular*}{\textwidth}{@{\extracolsep{\fill}}lccrrrr@{}}
\toprule
& & & \multicolumn{3}{c}{JudgeBiasBench}
& RewardBench~2 \\
\cmidrule(lr){4-6}
Configuration & $\alpha$ & $T$
& \shortstack{Original\\accuracy $\uparrow$}
& \shortstack{Rewritten\\accuracy $\uparrow$}
& \shortstack{Conditional\\flip rate $\downarrow$}
& \shortstack{Judge\\accuracy $\uparrow$} \\
\midrule
Uniform & --- & --- & 80.54 & 60.31 & 30.99 & 62.25 \\
AP-Contrast (default)
& 0.80 & 0.15 & 78.81 & 71.24 & 20.93 & 69.33 \\
\midrule
Temperature
& 0.80 & 0.10 & 75.64 & 74.58 & 17.84 & 70.99 \\
& 0.80 & 0.20 & 80.01 & 66.74 & 24.99 & 66.22 \\
& 0.80 & 0.25 & 78.77 & 66.04 & 25.80 & 67.08 \\
\midrule
Midpoint
& 0.70 & 0.15 & 79.17 & 68.48 & 23.06 & 67.99 \\
& 0.90 & 0.15 & 76.24 & 73.21 & 18.53 & 70.40 \\
\bottomrule
\end{tabular*}
\endgroup
\end{table*}

\paragraph{Annotation model training budget.}
\label{app:sensitivity1}

\begin{figure}[!htb]
\centering
\includegraphics[width=0.45\textwidth]{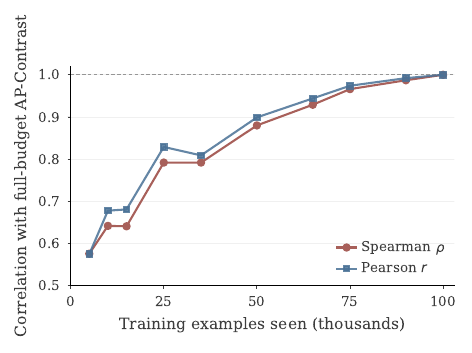}
\caption{Correlation of held-out contrast scores with the final 100k-example reference as the annotation model training budget increases.}
\label{fig:sensitivity}
\end{figure}

We score the same held-out 20k examples after 5k, 10k, 15k, 25k, 35k,
50k, 65k, 75k, 90k, and 100k training examples. Spearman agreement with the
final checkpoint rises from $0.576$ at 5k to $0.966$ at 75k
(Figure~\ref{fig:sensitivity}).

\paragraph{Weighting hyperparameters.}
\label{app:hyperparameter-sensitivity}

In the main experiment, we choose the defaults $\alpha=0.8$ and $T=0.15$ based on their operational interpretations. The midpoint centers the weighting transition at the 80th reference percentile, emphasizing upper-tail contrasts while retaining lower-percentile annotations. The temperature provides a smooth transition while maintaining weight differentiation. To assess sensitivity, we vary each parameter while holding the other fixed and retrain the reward models (Table~\ref{tab:hyperparameter-sensitivity}).

All evaluated configurations outperform uniform weighting in rewritten-pair accuracy, conditional flip rate, and RewardBench~2 accuracy. Lowering $T$ to $0.10$ or increasing $\alpha$ to $0.90$ improves these metrics over the default, suggesting benefits from placing greater emphasis on high-percentile annotations in this setting. Original-pair accuracy does not consistently improve, indicating a trade-off with robustness to misleading cues.
\end{document}